\documentclass[letterpaper,journal]{IEEEtran}
\usepackage{amsmath,amsfonts}
\usepackage{algorithmic}
\usepackage{algorithm}
\usepackage{array}
\usepackage[caption=false,font=normalsize,labelfont=sf,textfont=sf]{subfig}
\usepackage{textcomp}
\usepackage{stfloats}
\usepackage{url}
\usepackage{verbatim}
\usepackage{graphicx}
\usepackage{cite}
\usepackage{adjustbox}
\usepackage{amssymb}
\usepackage{booktabs}
\usepackage{tabularx}
\usepackage[table]{xcolor}
\usepackage{longtable}
\usepackage{url}
\usepackage[hidelinks]{hyperref}

\begin{document}

\title{EgoLayout: Towards a Structured Human-Understandable Scene Representation from Egocentric Views}

\author{Yue Wang, Yu Zhao, Meishan Zhang, Guohong Fu, Min Zhang \IEEEmembership{Member, IEEE} 
\thanks{Y. Wang and G. Fu are with School of Computer Science and Technology, Soochow University, Suzhou, China.}
\thanks{Y. Zhao, M. Zhang and M. Zhang are with Institute of Computing and Intelligence, Harbin Institute of Technology (Shenzhen), Shenzhen, China.}
\thanks{Corresponding Author: G. Fu (email: ghfu@suda.edu.cn)}
}



\maketitle

\begin{abstract}
When a robot communicates its understanding of a scene to a person, both need a shared reference for where objects are and which way they face. Text descriptions and images can leave users to infer the overall arrangement, while detailed 3D reconstructions can require visual search to locate relevant objects. We present EgoLayout, a compact, object-centric representation that makes positions and headings explicit in a shared egocentric frame. It encodes object positions as integer coordinates on a $5\times5\times5$ grid and represents horizontal headings using eight directions spaced $45^\circ$ apart. In a within-participant study with 16 participants, users reconstructed scene layouts from EgoLayout, text descriptions, multiview images, or 3D Gaussian splatting. With EgoLayout, participants achieved 96.93\% spatial relation accuracy, compared with 65.24\%--71.68\% across the three alternatives. They also reported lower mental demand than with text or images and completed the task faster than with text. To examine whether vision-language models can generate EgoLayout, we introduce EgoLayout-Bench, which evaluates spatial attribute recovery for 7,240 specified objects across 1,584 scenes from two or three egocentric images per scene. Evaluations of ten models show that recovering positions and headings remains challenging. The study demonstrates the value of making object positions and headings explicit for human spatial understanding and highlights the need for more reliable layout generation in embodied human--robot interaction. The project page is available at \url{https://egolayout.github.io/}.
\end{abstract}


\begin{figure*}[!t]
  \centering
  \subfloat[Communication Interface]{%
    \includegraphics[height=0.28\textheight]{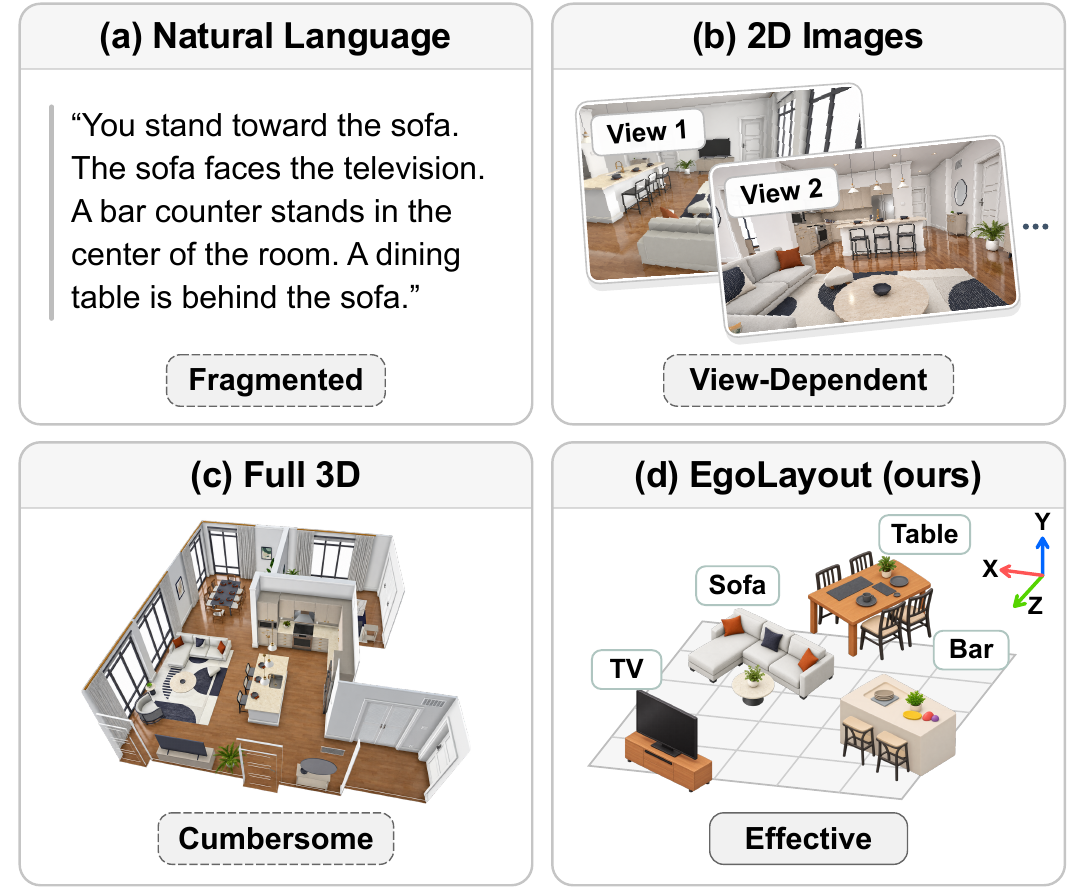}}
  \hfill
  \subfloat[Perception and Understanding]{%
    \includegraphics[height=0.28\textheight]{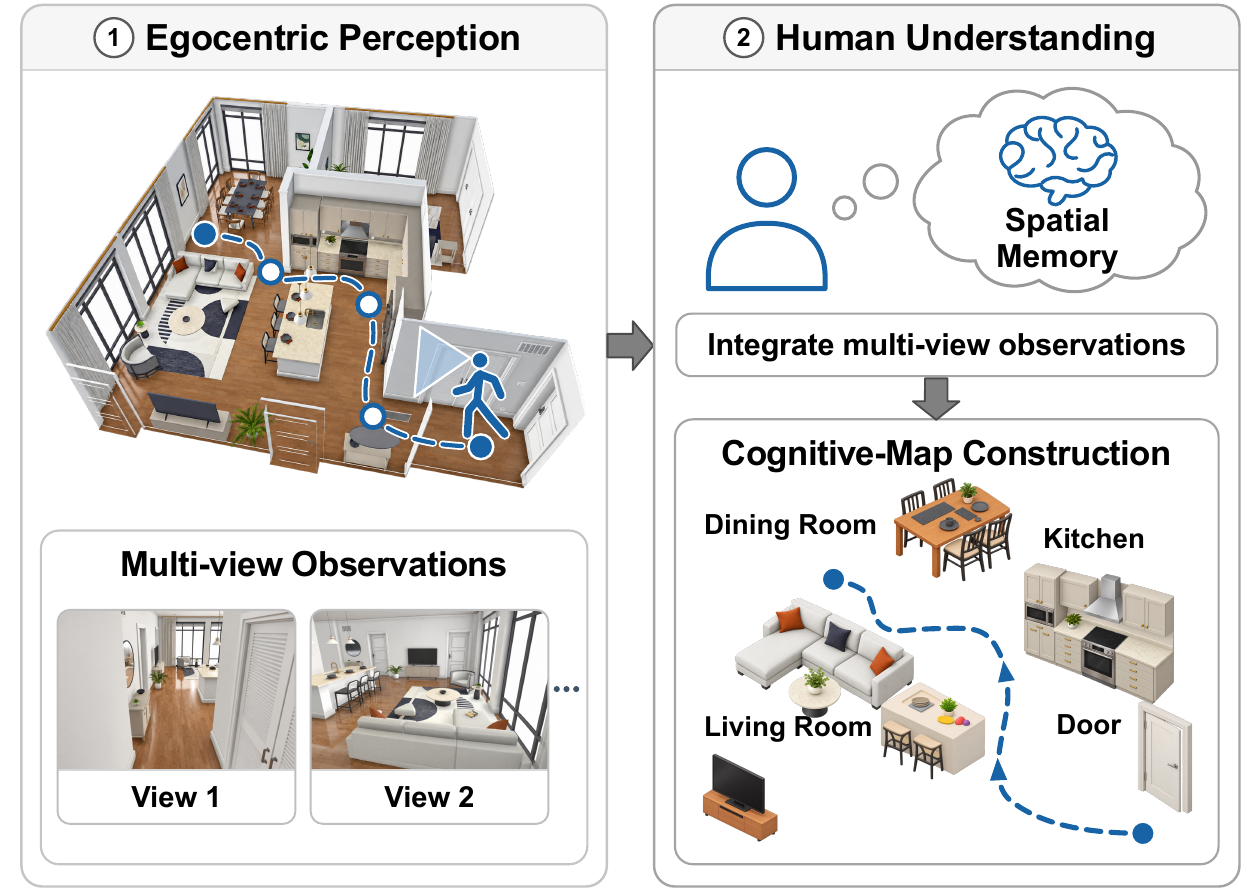}}
  \caption{Spatial representations and human spatial cognition. The left panel compares different spatial representations, while the right panel illustrates the process of human spatial cognition through egocentric observations across viewpoints and the construction of a cognitive-map representation.}
  \label{fig:introduction}
\vspace{-1em}
\end{figure*}

\section{Introduction}
Communicating the spatial organization of a scene is important for intelligent systems that interact with people in the physical world.
In robotic and embodied applications, users may need to understand where objects are, how they are oriented, and how they relate to the surrounding environment~\cite{dougan2020impact,walker2024cyber,huang2025gaussiannexus}.
An intelligent system must therefore do more than recognize scene content, and it must express spatial information in a form that people can readily interpret and use.
As vision-language models (VLMs) increasingly connect visual perception with natural language interaction, the representation through which scene information is communicated becomes an important interface between machine perception and human understanding.
This raises a central question: \textbf{how can spatial information distributed across egocentric observations be organized and presented to support accurate and efficient human understanding?}

Common scene representations, as illustrated in the left panel of Fig.~\ref{fig:introduction}(a)–(c), offer different advantages but also impose different demands on users. 
\textbf{Natural language} descriptions communicate object semantics and selected spatial relations, yet describing a scene through successive sentences requires users to mentally assemble those relations into an overall spatial configuration. 
\textbf{Two-dimensional images} preserve visual appearance, but depth, occlusion, and viewpoint differences can make the underlying three-dimensional arrangement difficult to recover. With multiple images, users must additionally identify corresponding objects and reconcile observations across viewpoints. 
\textbf{Rich three-dimensional reconstructions} provide an alternative by preserving scene geometry and appearance, although extracting essential object positions and orientations may still require visual search and viewpoint manipulation, thereby increasing users’ cognitive load.
Moreover, rendering and interacting with such reconstructions can incur substantial computational costs, potentially reducing system responsiveness and disrupting the fluidity of user interaction.
These considerations motivate an explicit, object-centric representation that directly exposes the spatial information needed to understand a scene.

We introduce EgoLayout, a spatial scene representation that organizes object identities, visibility, three-dimensional positions, sizes, and headings within a simplified grid coordinate system.
EgoLayout consolidates information into a unified object-level description, with its spatial axes aligned to a designated reference view. 
The resulting representation can be rendered as an explicit three-dimensional layout, allowing users to inspect the spatial arrangement of objects without reconstructing it fully. 
Object-centric abstraction emphasizes positions, extents, and orientations while reducing visual detail that is incidental to the spatial task. 
At the same time, its structured form supports computational processing, providing a common basis for machine-generated scene descriptions and human-facing spatial visualization.
The motivation for EgoLayout is to make spatial information easier to access and use.
As illustrated in the right panel of Fig.~\ref{fig:introduction}, human spatial cognition often integrates observations across viewpoints to maintain an understanding of objects and their relationships \cite{wang2000updating,wang2002human,shelton1997multiple,burgess2006spatial}.
EgoLayout externalizes part of this integration, i.e., observations that would otherwise need to be mentally reconciled are organized into a shared spatial layout.
We hypothesize that this explicit organization can help people recover scene configurations more accurately and reduce the effort required to interpret spatial information. Such a representation could support embodied applications in which an agent communicates its understanding of the environment to a person, including explaining object locations, establishing shared spatial references, and assisting with scene-related instructions.

To investigate the effectiveness of EgoLayout as a representation, we designed
a 16-participant within-participant user study. Friedman tests revealed significant condition effects across all four spatial-reconstruction measures (all Holm-adjusted $p<0.05$; Kendall's $W=0.389$-$0.713$), with Holm-corrected pairwise comparisons confirming that EgoLayout significantly outperforms all alternative conditions. Subjective assessments further showed that EgoLayout leads to significantly lower mental demand and greater ease of understanding than Images and Text, and receives the most favorable overall preference ranking. 
These findings demonstrate that explicit object-centric three-dimensional representations provide effective spatial references for accurate scene reconstruction while reducing users' cognitive effort.

For this representation to serve as an interface for intelligent systems, models must also be able to construct it from visual observations.
We therefore formulate EgoLayout generation as a task in which a VLM receives multiple egocentric RGB images and a predefined set of target objects, and predicts their structured spatial states in the shared reference frame.
We construct EgoLayout-Bench, comprising 1,584 scenes of diverse types and 7,240 targets, to assess this capability. Evaluations of ten VLMs reveal substantial room for improvement, particularly in recovering object positions and headings.
These findings identify a gap between the utility of explicit spatial layouts for human understanding and current models’ ability to generate their underlying spatial information reliably.

Overall, our contributions can be summarized as follows:
\begin{itemize}
\item We propose EgoLayout, a compact and unified object-centric representation, designed to provide essential spatial information for scene understanding while reducing human cognitive load.

\item We conduct a controlled user study, demonstrating that the proposed formulation is compatible with human interaction and supports effective scene-layout reconstruction.

\item We construct EgoLayout-Bench and evaluate ten VLMs across different scales and training objectives, revealing persistent limitations in generating reliable object-level spatial representations for human understanding.
\end{itemize}

\section{Related Work}
\label{sec:related_work}

\subsection{User-Facing Spatial Representations}
\label{sec:related_work_spatial_format}

Spatial communication enables people to act on an embodied system's observations, from locating misplaced items to guiding work at remote sites.

With \textit{natural language}, Doğan et al.~\cite{dougan2020impact} showed that perspective-aware spatial descriptions helped participants locate target objects faster and identify them more accurately.
WorldScribe~\cite{chang2024worldscribe} supports users in exploring their surroundings by providing brief descriptions during active scanning and richer spatial context when they focus on an area.
MemPal~\cite{maniar2025mempal} helps users locate misplaced objects through spoken descriptions of their last-seen locations, including the room and surrounding scene context.

GO-Finder~\cite{yagi2021go} supports object finding through \textit{two-dimensional images}. Users select an object from a timeline of thumbnails and view the first-person image of its last appearance to identify its location from the surrounding scene.
In remote robot assembly, Fussell et al.~\cite{fussell2003effects} found that a fixed, wide-angle view of the workspace helped remote helpers coordinate more effectively and complete tasks faster than audio-only communication.
Periscope~\cite{praveena2023periscope} provides a shared live view of the workspace that both collaborators can adjust to inspect task objects, while the robot automatically tracks the worker's hand to keep ongoing actions in view.

Fusing observations into a \textit{rich three-dimensional reconstruction} provides intuitive spatial information and enables exploration from arbitrary viewpoints. 
Remote operators can interactively measure spatial dimensions in a 3D scene reconstructed by a mobile robot~\cite{stotko2019vr} or view a robot's position and orientation within a building-scale point cloud~\cite{walker2024cyber}.
GaussianNexus~\cite{huang2025gaussiannexus} allows remote collaborators to freely explore a photorealistic room model and observe layout changes as local users move furniture.

These forms of presentation place different demands on users seeking to understand the spatial distribution within a scene. 
Natural language descriptions present spatial relations sequentially, requiring users to mentally integrate separate statements into a coherent scene layout rather than perceive the configuration directly~\cite{uttal2006words,brunye2008working}.
A single camera view leaves depth implicit, and objects may occlude one another. Multiple views provide complementary visual cues, but require users to establish cross-view correspondences and align spatial information from different viewpoints within a common reference frame.~\cite{adamou2014integration,meilinger2011integration,tarr1998three}.
In 3D point clouds, selecting key geometric features can be difficult due to distance-dependent point rendering and self-occlusion, which can cause multiple points to overlap in screen space~\cite{kent2020leveraging}. For Gaussian-splatting scenes, updating dynamic content can be computationally demanding. In GaussianNexus~\cite{huang2025gaussiannexus}, participants reported perceptible delays when furniture moved, reflecting latency in synchronizing object updates with the remote display.

To mitigate these issues, we adopt a compact, object-centric representation that encodes object positions, dimensions and orientations in a common reference frame, providing consistent spatial cues across viewpoints while reducing the computational cost of scene rendering.

\subsection{Benchmarks for Spatial Intelligence}
\label{sec:related_work_spatial_benchmarks}
Existing spatial intelligence benchmarks evaluate VLMs across a range of capabilities, including geometric perception, spatial relation understanding, and reasoning about object configurations.

At the single-image level, SpatialSense~\cite{yang2019spatialsense} evaluates spatial relation recognition with reduced language and 2D layout biases,  while EmbSpatial-Bench~\cite{du2024embspatial} uses an egocentric image to assess directional relations and object proximity to the camera. SpatialRGPT-Bench~\cite{cheng2024spatialrgpt} assesses qualitative relations and metric estimates of object dimensions, distances, and directions, while 3DSRBench~\cite{ma20253dsrbench} covers height, location, orientation, and multi-object reasoning, including robustness to uncommon camera viewpoints. ViewSpatial-Bench~\cite{li2026viewspatial} examines perspective-dependent localization through relative direction and orientation questions in camera and human reference frames.

For multi-image understanding, MultiSPA~\cite{xu2026multi} evaluates point correspondence and motion estimation from paired images. SPAR-Bench~\cite{zhang2026flatland} complements single-view tasks with questions that require combining views to judge object relations from a designated viewpoint. MMSI-Bench~\cite{yang2026mmsi} requires evidence across images for relational and multi-step questions, while MV-RoboBench~\cite{feng2025seeing} uses synchronized camera views to assess object matching and manipulation planning. In egocentric video, VSI-Bench~\cite{yang2025thinking} tests recall of scene layout and object appearance order, whereas Disjoint-3DQA~\cite{ravi2025out} targets relations between objects never visible in the same frame. OmniSpatial~\cite{jia2026omnispatial} includes motion prediction from short frame sequences, while SpatialScore~\cite{wu2026spatialscore} combines single-image tasks with point tracking across images and temporal reasoning in videos. Task-specific scores leave open whether models can jointly associate objects across views and recover their spatial attributes in a shared 3D frame.

Recent work has also begun to evaluate explicit structural outputs. CRISP~\cite{li2026hallucination} couples spatial QA with metric 3D scene graph construction and checks consistency between the two outputs. Its single-view, object-centered subgraphs provide an assessment of geometric grounding, leaving the integration of identities and spatial states across multiple observations outside its evaluation setting. Building on these progression, EgoLayout-Bench evaluates EgoLayout through a unified structured output for the objects in a scene. Guided by human spatial cognition, models must consolidate multiple egocentric observations, associate object instances across views, and jointly predict visibility, 3D position, size, and orientation in the coordinate frame anchored to reference view.

\section{EgoLayout}

\subsection{Representation Design}

When a robot describes a scene to a person, both need to know which objects are being discussed, where they are, and which way they face. EgoLayout makes these attributes explicit in a single schematic layout. The person can inspect the arrangement of objects from a shared reference frame without first reconciling separate images or locating each object in a detailed reconstruction. The representation stores a small set of attributes for each object and can be rendered with simple geometric proxies and direction cues. In embodied human-robot interaction, this layout could help a person identify an object, confirm which direction an instruction refers to, or correct the robot's understanding before an action. We design the layout for spatial communication at this level of detail.

\paragraph{Shared reference frame}
A layout is expressed relative to the observed scene region, with axes oriented by a designated reference view. The positive $x$-axis points to the observer's right, the positive $y$-axis points upward against gravity, and the positive $z$-axis follows the reference viewing direction projected onto the horizontal plane. The layout origin is the estimated center of the scene region jointly observed across the input views. Thus, the first view sets the meaning of right and forward, while the layout origin sets the point relative to which positions are described. The interface indicates the axes so that these meanings stay fixed when the user rotates the display.

\paragraph{Object positions}
Each object is represented by its center on a $5\times5\times5$ grid. Its position code is
\begin{equation}
    \mathbf{p}_i=(p_{i,x},p_{i,y},p_{i,z})
    \in \mathcal{P},\qquad
    \mathcal{P}=\{-2,-1,0,1,2\}^3.
\end{equation}
We choose five levels per axis so that a central band is complemented by two levels of displacement on each side. Three levels would indicate which side of the center an object is on, but would merge all displacements to that side. Five levels can distinguish, for example, two objects that both lie to the right of the scene center but differ in how far to the right they are. More levels would allow finer distinctions and would also require more precise estimates from sparse views. The five-level grid is a design choice for conveying coarse arrangements. Its integers are ordered, scene-relative labels. Equal steps in the schematic express changes in code, with physical distances depending on the scene scale and the code-assignment rule. Different objects may share a cell and are still represented by separate entries.

\paragraph{Object headings}
An object's heading describes the direction in which its intrinsic front faces in the horizontal plane. For an object with a meaningful and inferable front, we project the front direction onto the $xz$-plane and represent it by one of eight directions at $45^\circ$ intervals. The code set is
\begin{equation}
    \mathcal{H}_8 =
    \bigl\{(a,0,b): a,b\in\{-1,0,1\},\ (a,b)\ne(0,0)\bigr\}.
\end{equation}
For example, $(0,0,1)$ denotes forward, $(1,0,0)$ denotes right, and $(1,0,1)$ denotes diagonally forward and right. We take $+z$ as zero angle and measure heading angles toward $+x$. The code is the direction with the smallest circular angular difference from the projected front. Diagonal codes are normalized when computing angles. The eight directions retain diagonal distinctions without requiring a precise angle. A heading is recorded as null if the object has no meaningful front or the front cannot be inferred from the available evidence. For example, an object at $(1,0,-1)$ with heading $(1,0,1)$ lies to the right of the layout center and on its camera-facing side, and its front points diagonally forward and right.

\paragraph{Core layout and auxiliary attributes}
An EgoLayout is a set of entries $\{(q_i,l_i,\mathbf{p}_i,\mathbf{h}_i)\}_i$, where $q_i$ is an instance identifier, $l_i$ is a category label, and $\mathbf{h}_i\in\mathcal{H}_8\cup\{\varnothing\}$. Object size can supplement the display by indicating approximate extent. A list of views in which the object is visible can accompany the layout to record the observations that support an entry. Position and heading are the core spatial attributes and the focus of the human reconstruction task. The benchmark additionally requests size and view visibility to assess how well models recover these attributes.

\subsection{EgoLayout Generation Task}
\label{sec:task_definition}
\begin{figure}[!t]
  \centering
  \includegraphics[width=0.98\linewidth]{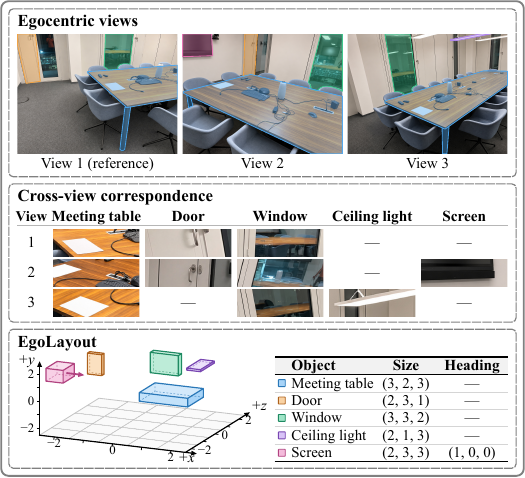}
  \caption{Overview of the EgoLayout Task.}
  \label{fig:task}
\end{figure}

To put this representation into practice, we define a generation task.
Given two or three egocentric RGB images of the same scene $\mathcal{I}=(I_1,\ldots,I_V)$, where $V\in\{2,3\}$ and $I_1$ is the reference view, the output places entities visible across the input views in a single grid (the EgoLayout presentation), with one entry per represented instance. Observations of the same object from different views are consolidated into the same entry.
The task is illustrated in Figure \ref{fig:task}.

To enable systematic evaluation of EgoLayout generation, we further introduce EgoLayout-Bench, which pairs multi-view egocentric observations with reference annotations of object-level spatial attributes. To focus the evaluation on spatial attribute recovery, each benchmark sample includes a predefined set of target objects, denoted by \(\mathcal{Q}=\{(q_i,l_i)\}_{i=1}^{N}\), where \(q_i\) and \(l_i\) represent the instance identifier and category label, respectively. For each target object, the expected output is a structured spatial description:

\begin{equation}
    \hat{o}_i =
    \bigl(
    q_i, l_i, \hat{\mathcal{V}}_i,
    \hat{\mathbf{p}}_i,
    \hat{\mathbf{s}}_i,
    \hat{\mathbf{h}}_i
    \bigr),
\end{equation}
where \(\hat{\mathcal{V}}_i\), \(\hat{\mathbf{p}}_i\), \(\hat{\mathbf{s}}_i\), and \(\hat{\mathbf{h}}_i\) denote the views in which the object is visible, its 3D position, 3D size, and horizontal orientation, respectively. 
Position and heading use the code sets defined above. The size code $\hat{\mathbf{s}}_i$ gives the extents along the shared $x$, $y$, and $z$ axes as small, medium, or large, encoded by $1$, $2$, and $3$, respectively. A size component may be null if its extent cannot be estimated.
Collectively, these object-centric spatial states constitute a unified, structured 3D representation of the scene.

\subsection{Scene Annotation Pipeline}
\label{subsec:scene_annotation}

Constructing EgoLayout-Bench requires reference annotations that associate the same object across observations and specify its position, extent, heading, and visibility in a shared coordinate frame. These attributes are not all available in a consistent form across existing egocentric datasets.
We therefore combine complementary sources and prepare object-level annotations that support a common evaluation protocol.

We select data that capture real-world environments, provide observations from multiple viewpoints, and support 3D scene reconstruction and annotation. Based on these criteria, we use ScanNet++~\cite{yeshwanth2023scannet++} and Ego4D~\cite{grauman2022ego4d} as complementary sources. ScanNet++ provides high-quality indoor reconstructions, registered multi-view images, and detailed 3D semantic and instance annotations. Ego4D contributes naturally captured egocentric videos spanning diverse everyday environments, broadening the range of scenes and viewing conditions available for benchmark construction.
Specifically, we consider all available ScanNet++ scenes as candidates and Ego4D videos annotated in EgoTracks~\cite{tang2023egotracks}. EgoTracks provides long-term object tracking annotations under substantial viewpoint changes, occlusions, and repeated object disappearance–reappearance cycles, making it well suited to studying cross-view object identity association.

\begin{figure*}[t]
  \includegraphics[width=\textwidth]{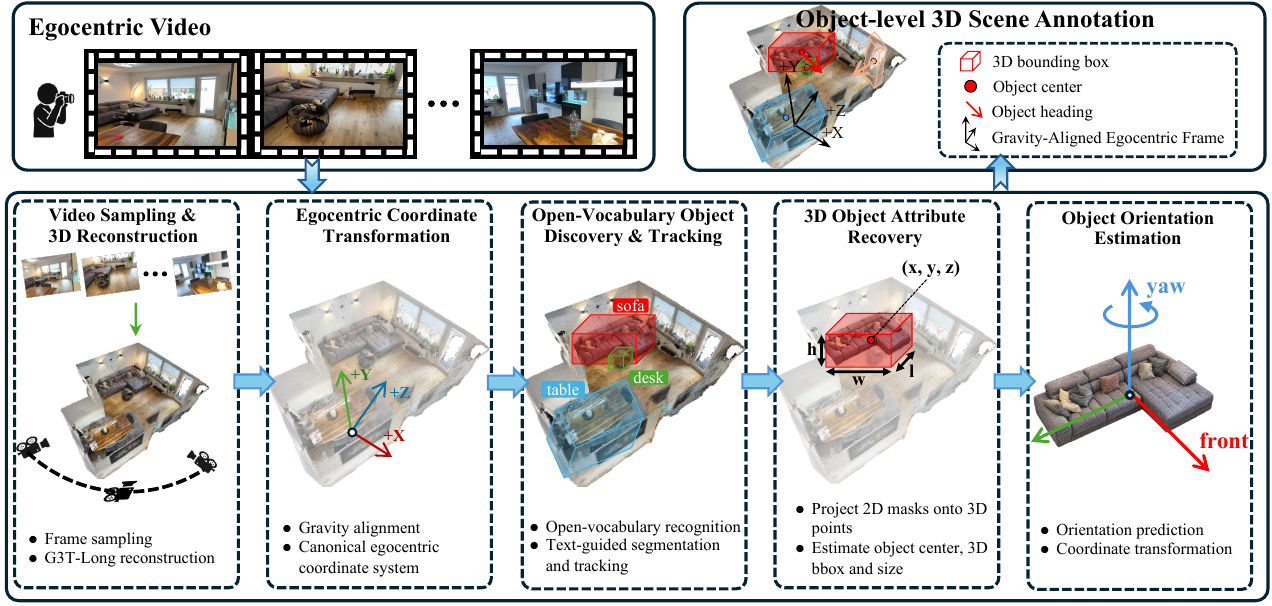} 
  \caption{Pipeline for constructing EgoLayout-Bench
}
  \label{fig:pipeline}
\end{figure*}

To include scenes that lack existing 3D annotations, we develop a reusable pipeline that produces object-centric scene representations with semantic labels, cross-frame instance associations, and 3D spatial attributes from egocentric RGB videos. As shown in Figure~\ref{fig:pipeline}, it comprises five stages:

\textit{Step-1 Video Sampling and 3D Reconstruction.}
We uniformly sample RGB frames from each egocentric video to form a sequence spanning the observation period, and apply G3T-Long~\cite{nagoor2026g3t} for long-sequence 3D reconstruction. Built upon VGGT~\cite{wang2025vggt}, G3T predicts gravity-aligned pointmaps directly from RGB images, while G3T-Long extends the overlapping-window reconstruction framework of VGGT-Long~\cite{deng2025vggt} to align local reconstructions into a unified scene representation. The resulting gravity-aligned geometry supports subsequent coordinate transformation and object-level annotation.

The reconstruction provides per-pixel 3D point maps and associated geometric confidence scores, together with camera intrinsics and poses for each frame. For frame \(t\), the point map and confidence scores are denoted as
\begin{equation}
    \mathbf{P}_{t}(u,v) \in \mathbb{R}^{3},
    \qquad
    \mathbf{C}_{t}(u,v) \in \mathbb{R},
\end{equation}
where \(\mathbf{P}_{t}(u,v)\) is the 3D coordinate corresponding to pixel \((u,v)\) in the unified gravity-aligned reference frame, and \(\mathbf{C}_{t}(u,v)\) is its geometric confidence score. The corresponding camera intrinsics and poses are denoted by \(\mathbf{K}_{t}\) and \(\mathbf{T}_{t}\), respectively.

\textit{Step-2 Canonical Egocentric Coordinate Transformation.}
Although G3T-Long provides gravity information, the horizontal axes may still vary with camera heading across different sequences. We therefore transform the reconstructed coordinates into a consistent egocentric frame anchored at the initial observation.
Specifically, we use the gravity direction and the camera orientation of the first frame from G3T-Long outputs to define the vertical and horizontal axes. The initial viewing direction is projected onto the plane orthogonal to gravity to obtain the forward direction corresponding to the observer's initial heading. Let \(\mathbf{o}_0\) denote the camera center in the first frame, \(\mathbf{f}_0\) its optical axis direction, and \(\mathbf{g}\) the unit gravity vector. The horizontal forward direction is computed as

\begin{equation}
\mathbf{f} =
\frac{
\mathbf{f}_0-(\mathbf{f}_0^{\top}\mathbf{g})\mathbf{g}
}{
\left\|
\mathbf{f}_0-(\mathbf{f}_0^{\top}\mathbf{g})\mathbf{g}
\right\|_2
}.
\end{equation}
The upward direction is $\mathbf{u}=-\mathbf{g}$. With the standard cross product in the reconstruction frame, the observer-right direction is

\begin{equation}
\mathbf{r} =
\frac{
\mathbf{f}\times\mathbf{u}
}{
\|\mathbf{f}\times\mathbf{u}\|_2
}.
\end{equation}
Any reconstructed point \(\mathbf{p}\) is transformed into the canonical egocentric coordinate frame as

\begin{equation}
\mathbf{p}_{\mathrm{ego}}
=
\begin{bmatrix}
\mathbf{r}&\mathbf{u}&\mathbf{f}
\end{bmatrix}^{\top}
(\mathbf{p}-\mathbf{o}_0).
\end{equation}
All object-level 3D attributes are subsequently represented in this frame.

\textit{Step-3 Open-Vocabulary Object Discovery and Tracking.}
To obtain semantically labeled object tracks with consistent identities across frames, we integrate open-vocabulary object discovery and tracking into a unified module for egocentric videos. 
Conventional closed-set detectors operate within a predefined set of categories~\cite{carion2020end}, whereas open-vocabulary detectors support text-guided detection beyond a fixed category set~\cite{liu2024grounding}.

Specifically, we first apply RAM++~\cite{huang2025open} to frames selected to provide broad scene coverage to identify candidate object categories. We retain category labels based on prediction confidence and supporting evidence across views, and use them as text prompts for SAM~3.1~\cite{carion2026sam} to segment and track object instances. This produces initial track fragments, each comprising frame-level masks associated with a provisional instance ID and a semantic category label.

To improve identity consistency under camera motion and occlusions, we associate and merge fragments with identical normalized labels based on spatiotemporal, geometric, and appearance evidence (Appendix~\ref{app:object_tracking}). The resulting tracks represent the associated object instances and are defined as
\begin{equation}
\begin{aligned}
    \mathcal{T} &= \{T_i\}_{i=1}^{K},\\
    T_i &= (\mathrm{id}_i,l_i,\mathcal{M}_i),\\
    \mathcal{M}_i &= \{M_{i,t} \mid t \in \mathcal{F}_i\},
\end{aligned}
\end{equation}
where $K$ is the number of retained object tracks, $\mathrm{id}_i$ is the consistent instance ID assigned to track $i$, and $l_i$ is its semantic category label. The set $\mathcal{F}_i$ contains the frame indices associated with the refined track, and $M_{i,t}\in\{0,1\}^{H\times W}$ denotes the binary mask of its object instance in frame $t$, with $H$ and $W$ denoting the frame height and width, respectively.

\textit{Step-4 3D Object Attribute Recovery.}
Given the object tracks $\mathcal{T}$, we recover object-level 3D spatial attributes in the shared egocentric coordinate frame. For each track $T_i$ and frame $t\in\mathcal{F}_i$, we extract the 3D points associated with its binary mask $M_{i,t}$:
\begin{equation}
\mathcal{S}_{i,t}
=
\left\{
\mathbf{P}^{\mathrm{ego}}_t(u,v)
\;\middle|\;
M_{i,t}(u,v)=1,\;
\mathbf{C}_t(u,v)\geq\tau_c
\right\},
\end{equation}
where $\mathbf{P}^{\mathrm{ego}}_t$ is the transformed point map, and $\tau_c$ is the geometric confidence threshold. We further apply median absolute deviation (MAD)-based outlier rejection to obtain the filtered point sets $\widetilde{\mathcal{S}}_{i,t}$. The frame indices retained for 3D attribute recovery are denoted by $\mathcal{F}_i^{\mathrm{valid}}\subseteq\mathcal{F}_i$ (Appendix~\ref{app:attribute_recovery}).

We estimate the object center by aggregating frame-level median centers:
\begin{equation}
\mathbf{c}_i
=
\operatorname{med}_{t\in\mathcal{F}_i^{\mathrm{valid}}}
\left(
\operatorname{med}_{\mathbf{p}\in\widetilde{\mathcal{S}}_{i,t}}
\mathbf{p}
\right),
\end{equation}
where both median operations med($\cdot$) are performed coordinate-wise.

For 3D bounding-box estimation, we pool the filtered points across retained frames. 
Then, radial filtering around the coordinate-wise median of the pooled points yields a core point set $\mathcal{S}_i$, from which the bounds are estimated using coordinate-wise quantiles:
\begin{equation}
\mathbf{b}_i^{\min}=Q_{0.02}(\mathcal{S}_i),
\qquad
\mathbf{b}_i^{\max}=Q_{0.98}(\mathcal{S}_i),
\end{equation}
where $Q_{\alpha}$ denotes the coordinate-wise $\alpha$-quantile. The resulting axis-aligned bounding box and extent vector are
\begin{equation}
\mathbf{B}_i=(\mathbf{b}_i^{\min},\mathbf{b}_i^{\max}),
\qquad
\mathbf{e}_i=\mathbf{b}_i^{\max}-\mathbf{b}_i^{\min}.
\end{equation}
Finally, we suppress duplicate instances based on 3D bounding-box overlap and repeated 2D mask agreement, obtaining a consolidated set of objects with their recovered 3D attributes.

\textit{Step-5 Object Orientation Estimation.}
We estimate the horizontal heading of each object in the shared egocentric coordinate frame.

For each retained instance $i$, we select the frame $t_i$ with the largest foreground mask area and extract a masked object crop. Then we apply Orient-Anything-V2~\cite{wang2026orient} to estimate the object's front direction $\mathbf{h}_i^{\mathrm{OA}}\in\mathbb{R}^3$ under the model's coordinate convention. This direction is transformed first to the camera frame and then to the shared egocentric frame:
\begin{equation}
\mathbf{h}_i^{\mathrm{ego}}
=
\mathbf{F}_{\mathrm{ego}\rightarrow c,t_i}^{\top}
\mathbf{A}_{\mathrm{OA}\rightarrow c}
\mathbf{h}_i^{\mathrm{OA}},
\end{equation}
where \(\mathbf{A}_{\mathrm{OA}\rightarrow c}\) maps direction vectors from the Orient-Anything-V2 coordinate convention to the camera coordinate convention, and \(\mathbf{F}_{\mathrm{ego}\rightarrow c,t_i}\) denotes the orthogonal change of basis from the shared egocentric frame to the camera frame of the selected frame \(t_i\).

We then project the transformed direction
\(\mathbf{h}_i^{\mathrm{ego}}=(h_x,h_y,h_z)^\top\)
onto the ground plane and normalize it to obtain the horizontal heading:
\begin{equation}
\mathbf{h}_i
=
\frac{(h_x,0,h_z)^\top}
{\sqrt{h_x^2+h_z^2}}.
\end{equation}
During annotation compilation, we mark the heading as unavailable ($\varnothing$) if no valid orientation estimate is obtained.

The pipeline produces detailed object-level 3D annotations in a unified format and coordinate convention, supporting consistent evaluation across data sources. Implementation details for each stage are provided in Appendix~\ref{app:annotation_details}.

\subsection{Benchmark Construction}
\subsubsection{Evaluation Set Construction}

\begin{figure*}[t]
  \includegraphics[width=\textwidth]{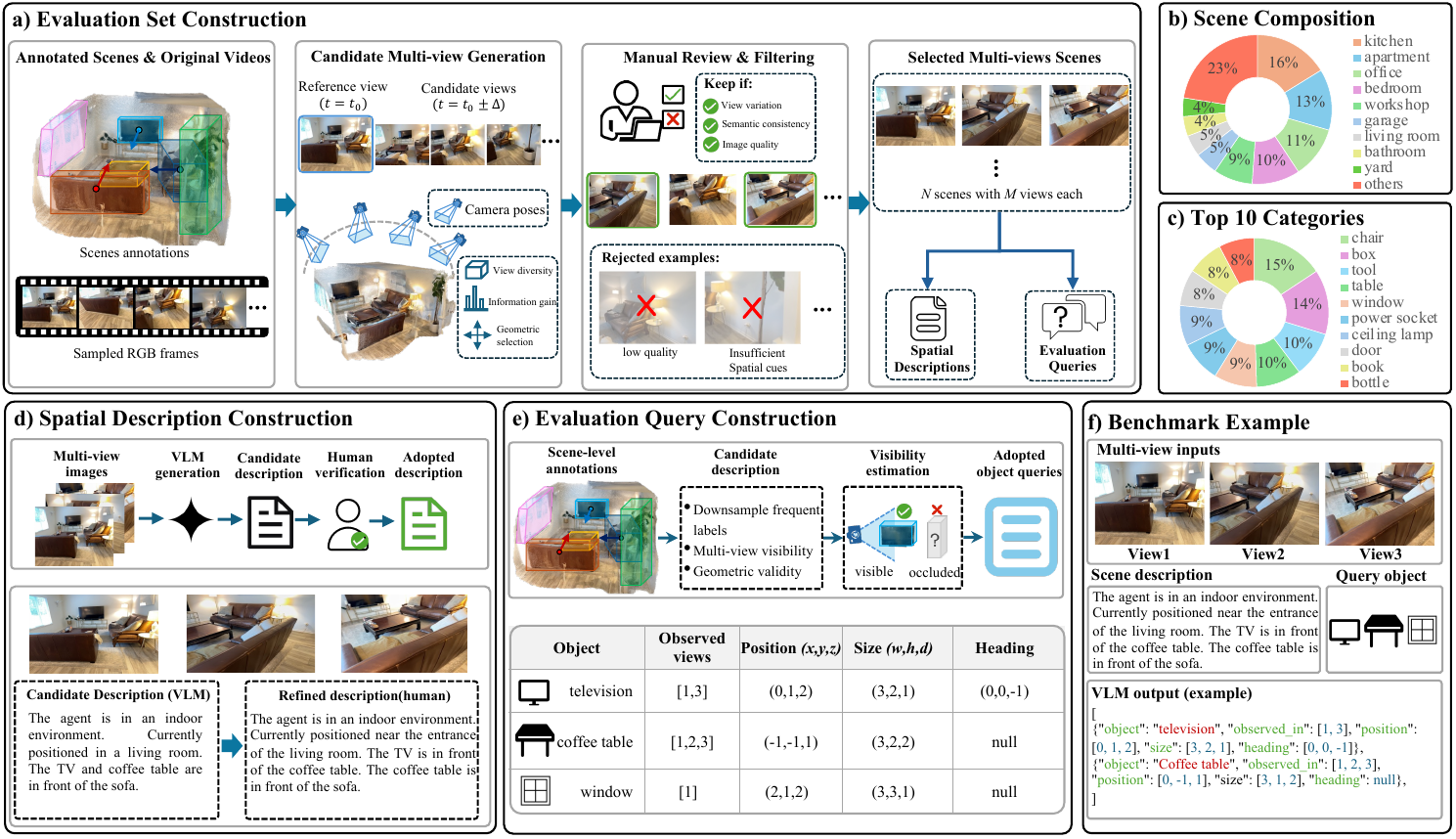} 
  \caption{Overall construction process and statistics of the evaluation set, where (f) presents a complete example of the constructed evaluation sample.}
  \label{fig:benchmark_construction}
\end{figure*}

The reconstruction and annotation pipeline provide object-level spatial annotations for each scene in the source datasets. To evaluate spatial integration across observations, we further select scene samples whose views are semantically consistent and exhibit sufficient viewpoint variation. We adopt a semi-automated procedure that combining automatic candidate generation with subsequent manual filtering.

For each annotated scene, we first generate candidate view sets based on potential information gain and viewpoint differences relative to the reference view (typically the first frame in the continuous image sequence). Then we manually review the candidates for informative cross-view spatial observations.
We adopt different view selection strategies for the two data sources. For ScanNet++, we select the first frame of the iPhone sequence as View~1 and manually choose one or two additional images from the generated candidates. These images should exhibit clear changes in camera position or orientation while retaining shared scene content with View~1.
For Ego4D, we likewise select the first video frame as View~1 and automatically select two supplementary views using the camera trajectories recovered by G3T-Long. We then conduct a scene-level manual review to ensure sufficient viewpoint variation, consistent scene content, and adequate image quality. The automatic selection algorithm, its parameters, and the manual filtering criteria mentioned above, together with the manual filtering interface, are provided in Appendix~\ref{app:view_selection}.

\begin{table}[t]
\centering
\caption{Statistics of the multi-view egocentric evaluation set and object-level 3D annotations.}
\label{tab:dataset_statistics}
\begin{tabular}{lrrr}
\toprule
Statistic & ScanNet++ & Ego4D & Total \\
\midrule
Scenes & 868 & 716 & \textbf{1,584} \\
Images & 2,447 & 2,148 & \textbf{4,595} \\
2-view Scenes & 157 & 0 & \textbf{157} \\
3-view Scenes & 711 & 716 & \textbf{1,427} \\
Scenes with Descriptions & 144 & 281 & \textbf{425} \\
Object Instances & 74,241 & 13,190 & \textbf{87,431} \\
3D Bounding Boxes & 74,241 & 13,190 & \textbf{87,431} \\
Available Headings & 73,418 & 13,190 & \textbf{86,608} \\
\bottomrule
\end{tabular}
\end{table}

As summarized in Table~\ref{tab:dataset_statistics}, the final evaluation set comprises 1,584 scenes, corresponding to a total of 4,595 RGB images. We retain 868 of the 895 candidate scenes from ScanNet++ and 716 of the 1,729 from Ego4D after manual review. The resulting set contains 157 two-view scenes and 1,427 three-view scenes. Across these scenes, we annotate 87,431 object instances, each with a 3D bounding box, of which 86,608 (99.06\%) have available orientation estimates.
The ScanNet++ subset contains 74,241 object instances with spatial attributes derived from official 3D scene annotations. Our pipeline further provides orientation estimates for 98.89\% of these instances. The Ego4D subset combines EgoTracks annotations with our reconstruction pipeline to recover object-level 3D attributes, yielding 13,190 annotated instances across diverse egocentric video sequences.
Fig~\ref{fig:benchmark_construction}(a) illustrates the evaluation set construction process, and Fig~\ref{fig:benchmark_construction}(b) presents the distribution of scene categories.

Additionally, to assess the value of EgoLayout's structured representations for human scene understanding, we manually select a subset of evaluation scenes and prepare a description for each. As illustrated in Fig~\ref{fig:benchmark_construction}(d), we first generate candidate descriptions using a frontier VLM, followed by manual verification and refinement. The resulting subset comprises 425 scenes with verified descriptions for the subsequent user study. Details of the model used, manual revision criteria, and review interface are provided in Appendix~\ref{app:scene_descriptions}.

\subsubsection{Evaluation Target Construction}

Variations in object discovery capabilities and category naming across VLMs, as well as uncertainties in automatically generated annotations under an open-ended setting, may confound the evaluation of EgoLayout Generation.
To mitigate these effects, a fixed set of target-object queries is defined for each scene. Thus, all models under evaluation are provided with the same predefined targets and required to construct the structured spatial representation specified by EgoLayout-Bench.

Query targets are selected from the object annotations produced by the pipeline described in Section~\ref{subsec:scene_annotation}. To limit the dominance of common categories and reduce ambiguity in target identification, we prioritize objects with distinctive category labels and assign each category a sampling weight inversely proportional to its instance count within each scene. We then filter candidates by visibility and geometric validity, favoring instances observed in multiple views. Detailed selection criteria are provided in Appendix~\ref{app:query_selection}.

For each selected target, we determine the set of views in which it is visible by projecting its 3D bounding box onto each image plane using the corresponding camera parameters and applying depth-based occlusion checks. The resulting visible-view set serves as the reference annotation for the Object Visibility and Cross-view Identity metrics. Fig~\ref{fig:benchmark_construction}(e) illustrates the evaluation query construction process, while Fig~\ref{fig:benchmark_construction}(c) shows the distribution of the ten most frequent target object categories. Details of the projection and occlusion checks are provided in Appendix~\ref{app:visibility_estimation}.

\begin{table}[t]
\centering
\caption{Statistics of evaluation queries used for metric computation.}
\label{tab:query_statistics}
\begin{tabular}{lrrr}
\toprule
Statistic & ScanNet++ & Ego4D & Total \\
\midrule
Query Objects & 4,430 & 2,810 & \textbf{7,240} \\
Visibility Evaluation & 4,430 & 2,810 & \textbf{7,240} \\
Cross-view Identity Evaluation & 2,596 & 2,232 & \textbf{4,828} \\
Position/Size Evaluation Axes & 13,290 & 8,430 & \textbf{21,720} \\
Heading Evaluation & 2,764 & 1,721 & \textbf{4,485} \\
\bottomrule
\end{tabular}
\end{table}

As summarized in Table~\ref{tab:query_statistics}, the final query set spans all 1,584 scenes and comprises 7,240 target objects: 4,430 from ScanNet++ and 2,810 from Ego4D. Object Visibility is evaluated on all targets, whereas 4,828 targets visible in multiple views are eligible for Cross-view Identity. Position and Size are evaluated separately along each of the three spatial axes, yielding 21,720 axis-level evaluations per metric. Heading is evaluated on the 4,485 targets with eligible orientation estimates.

\subsubsection{Metric Definitions}

To enable quantitative evaluation of EgoLayout, we establish a set of metrics for target matching, cross-view consistency, and 3D spatial attribute recovery.

Given a set of scenes, let \(N\) denote the total number of selected query targets. For each target \(i\), we introduce a matching indicator \(m_i\in\{0,1\}\), where \(m_i=1\) indicates that the evaluation parser associates a predicted object entry with the requested target. The number of matched targets is denoted as \(M=\sum_{i=1}^{N}m_i\). Let \(\mathcal{V}_i\) and \(\hat{\mathcal{V}}_i\) denote the annotated and predicted sets of visible views for target \(i\), respectively, where \(\hat{\mathcal{V}}_i=\emptyset\) for unmatched targets. 

The axis sets for position and size evaluation are defined as

\begin{equation}
A_p=\{x,y,z\},
\qquad
A_s=\{w,h,d\}.
\end{equation}
Here, \(x\), \(y\), and \(z\) denote the rightward, upward, and forward position axes, respectively, while \(w\), \(h\), and \(d\) represent object width, height, and depth, respectively.

All metrics use the same prediction-to-query matching procedure. Extra predictions outside the query set are excluded. 

\paragraph{Match Rate}
Match Rate measures coverage of the predefined queries by matched output entries
\begin{equation}
    \mathrm{MatchRate} = \frac{M}{N}
\end{equation}

\paragraph{Object Visibility}
Object Visibility evaluates whether correctly predict the views in which each target object is visible. It is computed using the intersection over union (IoU) between the annotated and predicted view sets:
\begin{equation}
    \mathrm{Visibility}
    =
    \frac{1}{N}
    \sum_{i=1}^{N}
    \frac{
        |\mathcal{V}_i \cap \hat{\mathcal{V}}_i|
    }{
        |\mathcal{V}_i \cup \hat{\mathcal{V}}_i|
    }.
\end{equation}

\paragraph{Cross-view Identity}
Cross-view Identity measures exact visible-view-set agreement for matched targets observed in multiple views.
It is computed over:
\begin{equation}
    \mathcal{C}
    =
    \{i:m_i=1,\ |\mathcal{V}_i|>1\},
\end{equation}
where \(\mathcal{C}\) denotes the set of matched targets with observations in at least two views. The metric is defined as
\begin{equation}
    \mathrm{CrossViewID}
    =
    \frac{1}{|\mathcal{C}|}
    \sum_{i \in \mathcal{C}}
    \mathbb{I}
    \bigl[
        \hat{\mathcal{V}}_i=\mathcal{V}_i
    \bigr],
\end{equation}
where \(\mathbb{I}[\cdot]\) is the indicator function.

\paragraph{Position Accuracy}
Position Accuracy measures the recovery of annotated 3D position codes:
\begin{equation}
    \mathrm{PositionAcc}
    =
    \frac{1}{3N}
    \sum_{i=1}^{N}
    \sum_{a\in A_p}
    \mathbb{I}
    \bigl[
        \hat{p}_{i,a}=p_{i,a}
        \land m_i=1
    \bigr],
\end{equation}
where \(p_{i,a}\) and \(\hat{p}_{i,a}\) denote the annotated and predicted position codes of target \(i\) along axis \(a\), respectively.

\paragraph{Size Accuracy}
Size Accuracy evaluates the recovery of annotated 3D size levels:
\begin{equation}
    \mathrm{SizeAcc}
    =
    \frac{1}{3N}
    \sum_{i=1}^{N}
    \sum_{a\in A_s}
    \mathbb{I}
    \bigl[
        \hat{s}_{i,a}=s_{i,a}
        \land m_i=1
    \bigr],
\end{equation}
where \(s_{i,a}\) and \(\hat{s}_{i,a}\) denote the annotated and predicted size levels along dimension \(a\), respectively. Width, height, and depth correspond to the \(x\), \(y\), and \(z\) extents.

\paragraph{Heading Accuracy}
Heading Accuracy evaluates whether predicted horizontal orientations fall within an angular tolerance of \(45^\circ\) from the annotated orientations, rather than requiring exact direction matching. 
Let \(\mathcal{H}\) denote the set of targets with eligible orientation annotation and valid heading prediction, and let \(\theta_i\) denote the angular error between valid predicted and annotated headings. The metric is defined as
\begin{equation}
    \mathrm{HeadingAcc}_{45^\circ}
    =
    \frac{1}{|\mathcal{H}|}
    \sum_{i\in\mathcal{H}}
    \mathbb{I}
    \bigl[
        m_i=1
        \land
        \hat{\mathbf{h}}_i\ \mathrm{valid}
        \land
        \theta_i\leq45^\circ
    \bigr].
\end{equation}

Only the horizontal components of the orientation vectors are considered:
\begin{equation}
    \mathbf{h}_i^{xz}
    =
    (h_{i,x},h_{i,z})^{\top},
    \qquad
    \hat{\mathbf{h}}_i^{xz}
    =
    (\hat{h}_{i,x},\hat{h}_{i,z})^{\top}.
\end{equation}

The angular error is computed as
\begin{equation}
    \theta_i =
    \frac{180^\circ}{\pi}
    \arccos\left(
        \operatorname{clip}\left(
            \frac{
                (\mathbf{h}_i^{xz})^\top
                \hat{\mathbf{h}}_i^{xz}
            }{
                \|\mathbf{h}_i^{xz}\|_2
                \|\hat{\mathbf{h}}_i^{xz}\|_2
            },
            -1, 1
        \right)
    \right).
\end{equation}

\paragraph{Score Aggregation}
For each metric, we first compute dataset-level micro-averaged scores separately on ScanNet++ and Ego4D, and then aggregate them using weights proportional to the number of evaluation scenes. Specifically, ScanNet++ and Ego4D contribute 54.80\% and 45.20\% of the overall score, respectively. This aggregation strategy avoids bias from different object densities across scenes while maintaining a balanced contribution from the two environment sources.

\section{Experiments}
We evaluate EgoLayout from two complementary perspectives. First, we examine whether its explicit object-centric layout helps people understand and reconstruct the spatial organization of a scene. Second, we evaluate whether current vision-language models can generate such layouts from two or three egocentric images. We address the first question through a within-participant user study and the second through EgoLayout-Bench. We present the user study first because the primary purpose of EgoLayout is to provide a clear and efficient spatial representation for human understanding.

\subsection{User Study}
The user study evaluates EgoLayout as a human-facing spatial representation. 
Specifically, we ask whether an explicit object-centric layout enables people to reconstruct a scene more accurately, efficiently, and easily than commonly used alternatives.
We conducted a within-participant study ($N=16$) to investigate this question. Based on a review of common scene representation formats, we selected four conditions for comparison: multi-view images (\textit{Images}), spatial descriptions (\textit{Text}), structured 3D layouts (\textit{3D Layout}), and 3D Gaussian Splatting (\textit{3D GS}). Under each condition, participants were asked to reconstruct a 3D scene based on the corresponding representation. Specifically, each trial required participants to use a shared editor to place three target objects relative to a fixed reference and specify their headings where applicable, within a 300-s time limit. Each participant completed four formal trials per condition, with condition order counterbalanced using a $4 \times 4$ balanced Latin square and scene assignments balanced across conditions. After excluding the 64 practice trials, all 256 formal trials were retained for analysis. The detailed allocation scheme is presented in the Appendix~\ref{app:allocation_scheme}.

Building on prior multidimensional evaluations of 3D interaction~\cite{besancon2017mouse,mikkelsen2025dof,li2025natural}, we assessed twelve measures across three dimensions, spanning spatial reconstruction, task efficiency and interaction, and subjective experience. Table~\ref{tab:hci-complete} reports the descriptive statistics and omnibus test results for all four conditions, with values presented as means $\pm$ between-participant SD across the 16 participant-level summaries. Specifically, position MAE and heading angular error are calculated using placed targets, with the latter further restricted to eligible targets with valid headings. Missing placements are counted as incorrect for relation accuracy. Task duration includes timeouts but excludes loading and the automatic orbit before timing in 3D Layout. Complete metric definitions, procedures, and rating anchors are provided in Appendix~\ref{app:hci-measures}.

For statistical analysis, we performed 200,000 within-participant  condition-label permutations of the Friedman statistic $Q$ ($df=3$), with Kendall's $W$ as the omnibus effect size. Table~\ref{tab:hci-complete} reports $Q$, unadjusted permutation $p$-values, Holm-adjusted $p$-values across 12 measures, and $W$. Additionally, Appendix~\ref{app:statistical_tests} reports two-sided exact paired signed-rank permutation tests with Holm correction across 72 comparisons. Significance is assessed at Holm-adjusted $p<0.05$. The main findings from the user study are summarized below:

\paragraph{3D Layout improves reconstruction accuracy}
All four spatial measures showed significant condition effects ($W=0.389$--$0.713$). 3D Layout achieved 96.93\% relation accuracy, 91.84\% position-code accuracy, a position MAE of 0.10 code levels, and a heading error of $1.76^\circ$ (Table~\ref{tab:hci-complete}). It significantly outperformed each alternative on all four measures after Holm correction (Appendix~\ref{app:statistical_tests}), with relation accuracy higher by 25.24--31.69 percentage points.

\paragraph{3D Layout reduces task duration, but not adjustment counts}
Timed duration differed across conditions ($Q(3)=24.900$, $p_{\mathrm{H}}<0.001$, $W=0.519$), with 3D Layout achieving the shortest mean duration (88.81\,s) and significantly outperforming Text ($p_{\mathrm{H}}=0.0038$). Despite this time advantage, 3D Layout had the highest mean adjustment count (6.65 events per target). Adjustment counts also differed overall ($Q(3)=10.500$, $p_{\mathrm{H}}=0.0242$, $W=0.219$), but no pairwise comparison involving 3D Layout reached significance after Holm correction, with all adjusted p-values being at least 0.4636, as detailed in Appendix~\ref{app:statistical_tests}

\paragraph{3D Layout is perceived as easier and less demanding}
Overall condition effects were significant for mental demand, ease of understanding, temporal demand, self-rated performance, and final preference rank, but not for physical demand ($Q(3)=6.395$, $p_{\mathrm{H}}=0.0931$, $W=0.133$). 3D Layout achieved the most favorable mean across all six measures. Pairwise comparisons showed that 3D Layout resulted in lower mental demand and greater ease of understanding than both Images and Text, as well as lower temporal demand than Text.

3D Layout received the most favorable preference ranking, with the lowest mean rank (1.44), followed by 3D GS (2.25), Images (2.44), and Text (3.88). Eleven of the 16 participants ranked 3D Layout first, and fourteen placed it among their top two choices. Preference ranks differed significantly across conditions ($Q(3)=29.625$, $p_{\mathrm{H}}<0.001$, $W=0.617$), with Holm-corrected pairwise comparisons confirming a significant preference for 3D Layout over Text. Together, these findings support the task-level utility of explicit object-centric spatial representations, which provide clear positional and directional references for layout reconstruction while offering a favorable subjective experience.

\begin{table*}[t]
\centering\footnotesize
\setlength{\tabcolsep}{2.4pt}
\renewcommand{\arraystretch}{1.05}
\caption{Descriptive results and omnibus statistics for all twelve user-study measures ($N=16$).}\label{tab:hci-complete}

\begin{tabular*}{\textwidth}{@{\extracolsep{\fill}}lcccccccc@{}}\toprule
 & \multicolumn{4}{c}{\textbf{Mean $\pm$ between-participant SD}} & \multicolumn{4}{c}{\textbf{Friedman omnibus test ($df=3$)}} \\
\cmidrule(lr){2-5}\cmidrule(lr){6-9}
\textbf{Measure} & \textbf{Images} & \textbf{Text} & \textbf{3D Layout} & \textbf{3D GS} & $Q$ & $p_{\rm perm}$ & $p_{\rm H}$ & $W$ \\
\midrule
\rowcolor{gray!15}
\multicolumn{9}{l}{\textbf{Spatial reconstruction}} \\
Relation accuracy (\%) $\uparrow$ & 71.68 $\pm$ 9.36 & 65.24 $\pm$ 8.68 & \textbf{96.93 $\pm$ 6.15} & 69.64 $\pm$ 12.51 & 31.125 & $5.00\!\times\!10^{-6}$ & $\boldsymbol{6.00\!\times\!10^{-5}}$ & 0.648 \\
Position accuracy (\%) $\uparrow$ & 46.35 $\pm$ 11.00 & 39.41 $\pm$ 7.19 & \textbf{91.84 $\pm$ 11.22} & 47.22 $\pm$ 11.79 & 34.212 & $5.00\!\times\!10^{-6}$ & $\boldsymbol{6.00\!\times\!10^{-5}}$ & 0.713 \\
Position MAE (code levels) $\downarrow$ & 0.63 $\pm$ 0.17 & 0.79 $\pm$ 0.15 & \textbf{0.10 $\pm$ 0.14} & 0.69 $\pm$ 0.19 & 32.032 & $5.00\!\times\!10^{-6}$ & $\boldsymbol{6.00\!\times\!10^{-5}}$ & 0.667 \\
Heading error ($^\circ$) $\downarrow$ & 13.36 $\pm$ 8.71 & 24.84 $\pm$ 22.56 & \textbf{1.76 $\pm$ 5.71} & 15.82 $\pm$ 14.31 & 18.685 & $9.50\!\times\!10^{-5}$ & $\boldsymbol{2.85\!\times\!10^{-4}}$ & 0.389 \\
\rowcolor{gray!15}
\multicolumn{9}{l}{\textbf{Efficiency and interaction}} \\
Timed duration (s) $\downarrow$ & 110.57 $\pm$ 49.53 & 147.70 $\pm$ 46.27 & \textbf{88.81 $\pm$ 31.57} & 110.38 $\pm$ 53.17 & 24.900 & $5.00\!\times\!10^{-6}$ & $\boldsymbol{6.00\!\times\!10^{-5}}$ & 0.519 \\
Adjustments per target & 5.95 $\pm$ 0.97 & 5.76 $\pm$ 0.82 & 6.65 $\pm$ 1.15 & 6.01 $\pm$ 1.16 & 10.500 & $0.0121$ & $\boldsymbol{0.0242}$ & 0.219 \\
\rowcolor{gray!15}
\multicolumn{9}{l}{\textbf{Subjective experience and preference}} \\
Mental demand (0--10) $\downarrow$ & 5.50 $\pm$ 1.59 & 7.69 $\pm$ 1.35 & \textbf{3.25 $\pm$ 1.81} & 4.38 $\pm$ 1.93 & 32.267 & $5.00\!\times\!10^{-6}$ & $\boldsymbol{6.00\!\times\!10^{-5}}$ & 0.672 \\
Ease of understanding (1--5) $\uparrow$ & 3.38 $\pm$ 0.72 & 2.19 $\pm$ 0.91 & \textbf{4.62 $\pm$ 0.62} & 3.81 $\pm$ 1.11 & 33.565 & $5.00\!\times\!10^{-6}$ & $\boldsymbol{6.00\!\times\!10^{-5}}$ & 0.699 \\
Temporal demand (0--10) $\downarrow$ & 3.56 $\pm$ 1.31 & 5.62 $\pm$ 2.13 & \textbf{2.31 $\pm$ 1.66} & 3.56 $\pm$ 1.90 & 24.800 & $1.00\!\times\!10^{-5}$ & $\boldsymbol{6.00\!\times\!10^{-5}}$ & 0.517 \\
Self-rated performance (0--10) $\uparrow$ & 6.31 $\pm$ 1.08 & 4.62 $\pm$ 2.13 & \textbf{7.50 $\pm$ 2.31} & 6.69 $\pm$ 1.54 & 20.114 & $3.00\!\times\!10^{-5}$ & $\boldsymbol{1.20\!\times\!10^{-4}}$ & 0.419 \\
Physical demand (0--10) $\downarrow$ & 4.88 $\pm$ 1.96 & 5.31 $\pm$ 1.70 & \textbf{4.12 $\pm$ 2.19} & 4.69 $\pm$ 2.30 & 6.395 & $0.0931$ & $0.0931$ & 0.133 \\
Final preference rank (1--4) $\downarrow$ & 2.44 $\pm$ 0.81 & 3.88 $\pm$ 0.50 & \textbf{1.44 $\pm$ 0.73} & 2.25 $\pm$ 0.77 & 29.625 & $5.00\!\times\!10^{-6}$ & $\boldsymbol{6.00\!\times\!10^{-5}}$ & 0.617 \\
\bottomrule\end{tabular*}
\par\smallskip
\noindent\begin{minipage}{\textwidth}
\footnotesize
Arrows indicate the favorable direction of condition means in the left-hand columns. Bold condition values indicate the best mean where a favorable direction is defined, while bold $p_{\rm H}$ values indicate statistical significance after Holm correction ($p_{\rm H}<0.05$).
\end{minipage}
\end{table*}

\subsection{EgoLayout-Bench Evaluation Setup}

To ensure fair comparisons, we use consistent inputs, task instructions, and output formats across all evaluated models. For each test sample, models receive two or three egocentric RGB images of the same scene, a selected list of target object IDs and category labels, together with the task instruction. The evaluation thus measures whether models can recover spatial information from multi-view RGB observations under a unified task setting.

All spatial predictions follow the View~1-aligned spatial axes and scene-centered position convention defined in Section~\ref{sec:task_definition}. For each target object, VLMs are prompted to jointly analyze the input views and predict the views in which the object is visible, its 3D position and size, and its horizontal orientation. To simplify the experimental setup and facilitate practical evaluation, position is discretized into five levels, $\{-2,-1,0,1,2\}$, along each spatial axis, while size is represented by three discrete levels, $\{1,2,3\}$, along each dimension. Horizontal orientation is represented by eight predefined directions at $45^\circ$ intervals. For objects without a meaningful or inferable front, their orientation is set to $\varnothing$.

All models are instructed to return their predictions in a predefined JSON format while preserving the supplied target IDs and ordering. All predictions are automatically processed using the same parsing and matching procedures for evaluation. All prompts used in the evaluation are provided in Appendix~\ref{app:prompt_task}.

\subsection{Evaluated Models}

To evaluate contemporary VLMs under the proposed benchmark, we select ten representative models, including six open-weight models and four proprietary models. Based on their design objectives and capability characteristics, we categorize them into three groups: general-purpose VLMs, spatially enhanced VLMs, and proprietary VLMs.

\paragraph{General-purpose Open-weight VLMs}
We select Qwen3-VL-8B-Instruct, InternVL3.5-8B, and Gemma~4~12B. Designed for a broad range of multimodal tasks, these models serve as general-purpose baselines for structured spatial representation.

\paragraph{Spatially Enhanced VLMs}
We evaluate SenseNova-SI-8B~\cite{cai2026scaling}, SpatialStack-Qwen3.5-4B~\cite{zhang2026spatialstack}, and Cambrian-S-7B~\cite{yang2026cambrian}. SenseNova-SI enhances spatial intelligence through specialized training data; SpatialStack fuses multi-level geometric features with language representations; and Cambrian-S incorporates spatial video instruction tuning. These models represent different approaches to enhancing spatial understanding.

\paragraph{Proprietary VLMs}
We evaluate Claude Sonnet~5, Gemini~3.1 Pro, GPT-5.6 Sol, and Qwen3.7 Plus as proprietary multimodal baselines.

Together, these models enable comparison across different model development paradigms and accessibility settings. Exact checkpoint details and inference settings are provided in Appendix~\ref{app:model_settings}.

\subsection{Evaluation Results}

\begin{table*}[!t]
\centering\footnotesize
\caption{VLM performance on EgoLayout-Bench (\%). Bold values mark column maxima.}
\label{tab:main_results}
\setlength{\tabcolsep}{5pt}
\renewcommand{\arraystretch}{1.08}
\begin{tabular*}{\textwidth}{@{\extracolsep{\fill}}lcccccc@{}}
\toprule
Model & MatchRate & Visibility & Cross-viewIdentity & PositionAcc & SizeAcc & HeadingAcc \\
\midrule
\rowcolor{gray!15}\multicolumn{7}{l}{\textbf{General-purpose}}\\
Qwen3-VL-8B & 98.34 & 72.67 & 56.01 & 32.41 & 47.88 & 31.87 \\
InternVL3.5-8B & \textbf{98.67} & 73.72 & 68.61 & 30.54 & 45.92 & 31.37 \\
Gemma4-12B & 95.56 & 72.86 & 65.46 & 27.15 & 54.27 & 50.76 \\
\rowcolor{gray!15}\multicolumn{7}{l}{\textbf{Spatially Enhanced}}\\
SenseNova-SI-8B & 79.97 & 57.75 & 59.08 & 15.61 & 40.81 & 37.42 \\
SpatialStack-4B & 55.90 & 41.71 & 56.19 & 18.07 & 19.79 & 22.99 \\
Cambrian-S-7B & 92.39 & 66.85 & \textbf{70.03} & 29.93 & 25.32 & \textbf{54.76} \\
\rowcolor{gray!15}\multicolumn{7}{l}{\textbf{Proprietary}}\\
Claude Sonnet 5 & 97.29 & 73.38 & 62.82 & 30.97 & 55.90 & 43.83 \\
Gemini 3.1 Pro & 89.65 & 70.31 & 67.20 & 32.64 & 55.04 & 50.33 \\
GPT-5.6 Sol & 98.19 & \textbf{77.23} & 69.98 & \textbf{34.21} & \textbf{60.26} & 51.09 \\
Qwen3.7 Plus & 97.48 & 75.85 & 66.18 & 32.23 & 57.20 & 46.05 \\
\bottomrule
\end{tabular*}
\end{table*}

Table \ref{tab:main_results} summarizes the overall evaluation results on EgoLayout-Bench. 
The evaluated VLMs generally achieve strong performance on output matching and visibility prediction, while showing large variations in cross-view association and 3D spatial attribute recovery. Detailed analyses of these capabilities are discussed as follows:

\paragraph{Proprietary VLMs Exhibit Varying Strengths Across Metrics}
Among all evaluated models, GPT-5.6 Sol achieves the highest scores on three metrics: Object Visibility (77.23\%), Position (34.21\%), and Size (60.26\%), with a Match Rate of 98.19\%.
However, its Position accuracy of 34.21\% indicates that jointly modeling depth information remains challenging. 
Among other proprietary models, Gemini~3.1 Pro achieves the highest Heading accuracy (50.33\%), while Qwen3.7 Plus also performs competitively in Visibility and Size. 
Overall, despite their strong general capabilities, proprietary VLMs achieve only moderate performance on EgoLayout.

\paragraph{General-purpose Models Show Competitive Cross-view Performance}
Among general-purpose models, InternVL3.5-8B achieves the most balanced results, obtaining the highest Match Rate across all evaluated models (98.67\%), a Cross-view Identity score of 68.61\%, close to GPT-5.6 Sol (69.98\%) and Cambrian-S-7B (70.03\%).
Qwen3-VL-8B and Gemma4-12B achieve the highest Position (32.41\%) and Heading (50.76\%) accuracies among general-purpose models, respectively, both comparable to those of proprietary models.
Overall, these models demonstrate competitive target matching and cross-view association, although accurate 3D attribute recovery, particularly for position and heading, remains challenging.

\paragraph{Spatial Specialization Does Not Guarantee Improved Structured Representation Capabilities}
Models with spatial-oriented training or explicit geometric modules, including SenseNova-SI-8B, SpatialStack-4B, and Cambrian-S-7B, exhibit varying spatial capabilities but no consistent advantage over general-purpose open-weight models on EgoLayout.
For example, SpatialStack-4B achieves a Match Rate of 55.90\% and relatively low scores on most spatial metrics, whereas Cambrian-S-7B obtains the highest Cross-view Identity score (70.03\%) and Heading accuracy (54.76\%) but only 25.32\% on Size.
These results indicate that improvements in specific spatial reasoning or geometric perception tasks do not necessarily transfer to structured 3D scene representation, which requires jointly modeling object identities, geometric attributes, and cross-view relationships.

Overall, these results highlight the gap between models' ability to recognize objects across views and construct coherent 3D scene representations.

\section{Conclusion}
In this paper, we introduced EgoLayout, a compact, object-centric scene representation that makes object positions and headings explicit in a shared egocentric frame.
In a controlled user study, participants reconstructed spatial relations more accurately with EgoLayout than with other representations.
We then formulated the EgoLayout generation task to study how embodied systems can produce such layouts from their own observations.
To support systematic evaluation of this task, we constructed EgoLayout-Bench, an accompanying dataset of 1,584 scenes with object-level spatial annotations. Evaluations on this benchmark show that recovering objects' spatial attributes within a scene remains challenging for vision–language models. 
To sum up, this work gives the spatial intelligence community a concrete way to study how embodied systems can recover scene layouts from egocentric observations and communicate them clearly to people.

\bibliographystyle{IEEEtran}
\bibliography{references}

\clearpage
\appendices
\section{Scene Annotation Details}
\label{app:annotation_details}

This appendix provides implementation details and parameter
settings for the stages of our scene annotation pipeline.

\subsection{3D Reconstruction Configuration}
\label{app:reconstruction}

We use the official G3T-Long implementation~\cite{nagoor2026g3t}, processing the sampled sequence in reconstruction windows of 50 frames with an overlap of 5 frames between consecutive windows. Loop closure is enabled to allow global optimization to jointly account for sequential submap alignments and detected loop-closure constraints. All remaining parameters for loop retrieval, registration, and global optimization follow the official default settings.

\subsection{Object Discovery and Track Refinement}
\label{app:object_tracking}

\paragraph{Category discovery}
We apply RAM++~\cite{huang2025open} to the manually selected multi-view frames of each video. For each view, category predictions with confidence scores of at least $0.80$ are retained. We normalize label formatting and count each label only once per view. For each label, we calculate the number of supporting views and the mean and maximum classification scores across these views. Labels are then ranked by mean score, with maximum score and support count used to break ties in that order. The top 12 labels are selected as prompts for subsequent segmentation. 

\paragraph{Segmentation and tracking}
We use the SAM~3.1 multiplex video predictor~\cite{carion2026sam}, processing each category prompt in a separate session. Tracking is performed on every second frame of the sampled sequence, including the final frame, with newly detected instances allowed to be added during forward propagation. The maximum number of tracked objects per session is set to 128, both grounding and post-processing batch sizes are set to 1, and the output probability threshold is set to $0.50$.

\paragraph{Track refinement}
To maintain consistent object identities across frames, we merge track fragments that may correspond to the same object. For each fragment $k$, which comprises frame-level masks assigned to a single object instance, we select up to five frames with the largest mask areas for geometric and appearance feature extraction. From these frames, we compute the 3D center $\mathbf{a}_k$ as the coordinate-wise median of frame-level median centers, the radius $r_k$ as the median frame-level 75th-percentile point-to-center distance, and the appearance descriptor $\mathbf{f}_k$ as an averaged, normalized within-mask color histogram.

For track fragments with selected frames in common, we compute the maximum mask IoU over these frames; a value of at least $0.50$ supports merging. For fragments without shared observation frames, merging requires:
\begin{equation}
\begin{gathered}
    \Delta_{k\ell} \leq 16,\\
    \|\mathbf{c}_k-\mathbf{c}_\ell\|_2
        \leq \max\{0.20, 1.25\min(r_k,r_\ell)\},\\
    \operatorname{cos}(\mathbf{a}_k,\mathbf{a}_\ell) \geq 0.80.
\end{gathered}
\end{equation}
Here, $\Delta_{k\ell}$ denotes the minimum frame-index gap between fragments in the original sampled sequence, and $\operatorname{cos}(\cdot,\cdot)$ denotes cosine similarity. Geometric distances are measured in reconstruction coordinate units.

\subsection{3D Attribute Recovery and Filtering}
\label{app:attribute_recovery}

\paragraph{Object-point filtering and observation validation}
To obtain reliable 3D points for each frame-level object observation within track $T_i$, we align its mask $M_{i,t}$ with the corresponding point map using nearest-neighbor resizing when their resolutions differ. Observations with fewer than 100 foreground pixels at the point-map resolution are discarded, and points with non-finite coordinates or confidence values are excluded.

To remove spatial outliers from each point set $\mathcal{S}_{i,t}$, we compute the coordinate-wise median and median absolute deviation (MAD):
\begin{equation}
\begin{aligned}
    m_a &= \operatorname{med}_{\mathbf{p}\in\mathcal{S}_{i,t}} p_a,\\
    d_a &= \operatorname{med}_{\mathbf{p}\in\mathcal{S}_{i,t}} |p_a-m_a|,
\end{aligned}
\end{equation}
where $a\in\{x,y,z\}$. We retain points satisfying $|p_a-m_a|\leq 10d_a$ for all axes with $d_a>0$, obtaining the filtered point set $\widetilde{\mathcal{S}}_{i,t}$.

Observations with empty filtered point sets are discarded. The remaining frame indices form $\mathcal{F}_i^{\mathrm{valid}}\subseteq\mathcal{F}_i$.

\paragraph{Bounding-box estimation}
To estimate object bounding boxes, we pool the filtered point sets across retained frames:
\begin{equation}
\mathcal{U}_i
=
\bigcup_{t\in\mathcal{F}_i^{\mathrm{valid}}}
\widetilde{\mathcal{S}}_{i,t}.
\end{equation}
When $|\mathcal{U}_i|\geq 20$, we apply radial filtering around the coordinate-wise median of $\mathcal{U}_i$. The resulting core point set $\mathcal{S}_i\subseteq\mathcal{U}_i$ is used to estimate the axis-aligned bounds from its coordinate-wise 2nd and 98th percentiles.

\paragraph{Instance filtering}
To exclude object tracks with insufficient 3D evidence, we retain $T_i$ if $|\mathcal{F}_i^{\mathrm{valid}}|\geq 5$. For $1\leq|\mathcal{F}_i^{\mathrm{valid}}|<5$, $T_i$ is retained only if its mean available SAM score is at least $0.75$ and it contains at least 1,000 filtered 3D points before bounding-box trimming.

We suppress duplicate instances using 3D axis-aligned bounding-box IoU and mask agreement. An instance is suppressed when its 3D IoU with a higher-priority retained instance is at least $0.50$ for identical normalized labels or $0.85$ for different labels. Alternatively, instances are considered duplicates if their 3D IoU is at least $0.05$ and their median 2D mask IoU is at least $0.80$, evaluated over at least two common frames.

\begin{figure*}[t]
  \includegraphics[width=\textwidth]{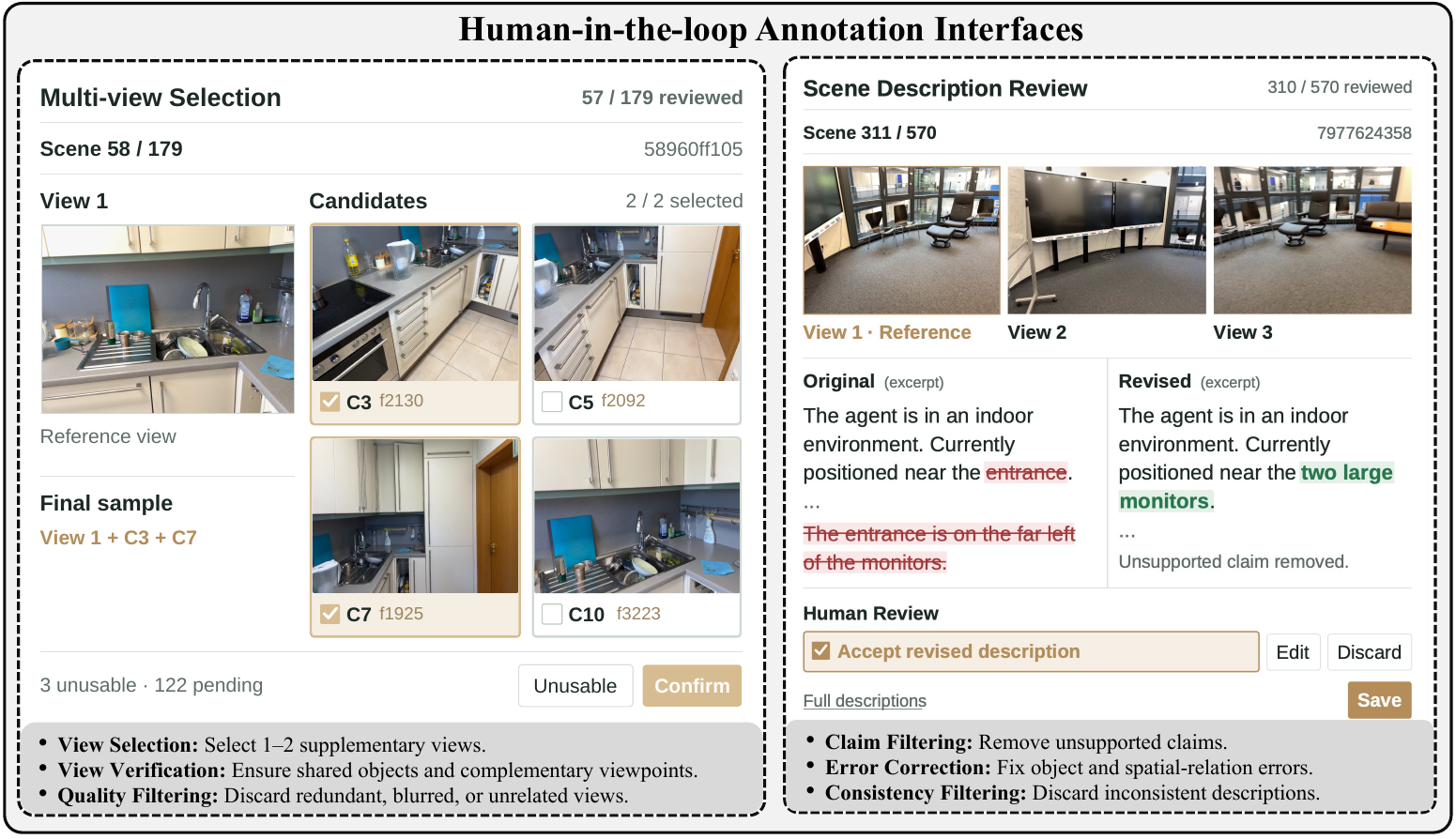} 
  \caption{Simplified Manual Review Interfaces for Multi-view Selection and Scene Description Review.}
  \label{fig:interface}
\end{figure*}

\begin{table*}[ht]
\centering
\footnotesize
\caption{Model identifiers and inference settings. Default denotes provider-determined settings not explicitly specified in the request.}
\label{tab:model_settings}
\setlength{\tabcolsep}{5pt}
\begin{tabularx}{\textwidth}{@{}p{3.7cm}Xcc@{}}
\toprule
Model & Checkpoint / API ID & Decoding & Max output tokens \\
\midrule
Qwen3-VL-8B-Instruct~\cite{bai2025qwen3} & \path{Qwen/Qwen3-VL-8B-Instruct} & Greedy & 1024 \\
InternVL3.5-8B~\cite{wang2025internvl3} & \path{OpenGVLab/InternVL3_5-8B-HF} & Greedy & 1024 \\
Gemma~4~12B~\cite{team2026gemma} & \path{google/gemma-4-12B-it} & Sampling & 1024 \\
SenseNova-SI-8B~\cite{cai2026scaling} & \path{sensenova/SenseNova-SI-1.3-InternVL3-8B} & Greedy & 1024 \\
SpatialStack-Qwen3.5-4B~\cite{zhang2026spatialstack} & \path{Journey9ni/SpatialStack-Qwen3.5-4B} & Greedy & 1024 \\
Cambrian-S-7B~\cite{yang2026cambrian} & \path{nyu-visionx/Cambrian-S-7B} & Greedy & 1024 \\
\midrule
Claude~Sonnet~5~\cite{anthropic2026claudesonnet5} & \path{claude-sonnet-5} & Default & 4096 \\
Gemini~3.1~Pro~\cite{team2023gemini} & \path{gemini-3.1-pro-preview} & Default & Default \\
GPT-5.6~Sol~\cite{singh2025openai} & \path{gpt-5.6-sol} & Default & Default \\
Qwen3.7~Plus~\cite{yang2025qwen3} & \path{qwen3.7-plus} & Default & Default \\
\bottomrule
\end{tabularx}
\end{table*}

\subsection{Object Orientation Estimation}

\paragraph{Frame selection and object cropping}
We select the frame with the largest nonempty foreground mask:
\begin{equation}
t_i = \arg\max_{t}\sum_{u,v}M_{i,t}(u,v),
\end{equation}
breaking ties by the earliest frame. 

The selected mask's tight bounding box is expanded by 25\% of its width and height on each side and clipped to the image boundaries. Pixels outside the mask are replaced with white. The masked RGB crop is resized while preserving its aspect ratio and then padded with white to $518\times518$ pixels.

\paragraph{Orientation decoding and coordinate conversion}
We decode azimuth $\phi_i$, elevation $\theta_i$, and in-plane rotation $\psi_i$ by argmax over the corresponding angle logits, with angular offsets of $0^\circ$, $-90^\circ$, and $-180^\circ$, respectively. After converting the decoded angles to radians, we compute the front direction as
\begin{equation}
\mathbf{h}_i^{\mathrm{OA}}
=
\mathbf{R}_x(\psi_i)
\mathbf{R}_y(\theta_i)
\mathbf{R}_z(-\phi_i)
(1,0,0)^\top,
\end{equation}
where local $+X$ defines the object-front direction, and $\mathbf{R}_x$, $\mathbf{R}_y$, and $\mathbf{R}_z$ denote rotations about the corresponding coordinate axes.

We convert this direction to the camera frame, with $+x$ rightward, $+y$ downward, and $+z$ forward, using
\begin{equation}
\mathbf{A}_{\mathrm{OA}\rightarrow c}
=
\begin{bmatrix}
0 & 1 & 0\\
0 & 0 & -1\\
-1 & 0 & 0
\end{bmatrix}.
\end{equation}
The camera-frame direction is then mapped to the shared egocentric frame using $\mathbf{F}_{\mathrm{ego}\rightarrow c,t_i}^{\top}$, followed by horizontal projection and normalization to obtain $\mathbf{h}_i$.

\paragraph{Unavailable headings}
We retain a heading only if its mask and crop are available, inference succeeds, and the transformed direction $\mathbf{h}_i^{\mathrm{ego}}$ is finite with a horizontal projection norm of at least $10^{-8}$. Under our annotation protocol, its orientation score must also be at least $0.5$, and the horizontal bounding-box aspect ratio must satisfy
\begin{equation}
\eta_i =
\frac{\max(e_{i,x},e_{i,z})}
{\max(\min(e_{i,x},e_{i,z}),10^{-8})}
\geq 1.25,
\end{equation}
where $e_{i,x}$ and $e_{i,z}$ are the continuous horizontal extents of the axis-aligned 3D bounding box. Headings failing any of these conditions are marked as unavailable ($\varnothing$).

\section{Benchmark Construction Details}
\label{app:benchmark_construction}

This appendix details the procedures and parameter settings for view selection, scene description preparation, target object selection, and visibility estimation.

\subsection{Multi-view Selection and Manual Review}
\label{app:view_selection}

\paragraph{ScanNet++ view selection}
We use the first frame of the iPhone sequence as View~1 and uniformly sample up to 360 subsequent frames. Candidate frames are ranked by camera proximity, viewpoint variation, and approximate shared scene coverage, estimated using camera parameters and projected object annotations. Based on this ranking, we greedily select up to ten candidates while reducing pose and temporal redundancy. Each selected candidate is then locally refined to favor sharper frames with similar camera poses.

Subsequently, five reviewers select one or two supplementary views that share recognizable objects with View~1 while providing distinct viewpoints and complementary spatial information, as illustrated in Fig.~\ref{fig:interface}. Redundant, blurred, or unrelated views are excluded, and scenes without suitable supplementary views are discarded.

\paragraph{Ego4D view selection}
We fix the first video frame as View~1 and greedily select two supplementary views from the $N_f$ frames used for G3T-Long reconstruction, indexed by $t=0,\ldots,N_f-1$. Let $\mathbf{c}_t$ and $\mathbf{f}_t$ denote the recovered camera center and unit forward direction of frame $t$, respectively. The set $\mathcal{J}$ contains the indices of frames already chosen as benchmark input views and is initialized as $\mathcal{J}=\{0\}$ for View~1. At each step, we select a frame $t\notin\mathcal{J}$ maximizing
\begin{equation}
\begin{aligned}
s(t;\mathcal{J}) ={}&
\min_{j\in\mathcal{J}}
\arccos(\mathbf{f}_t^\top\mathbf{f}_j)
+0.15\frac{\min_{j\in\mathcal{J}}|t-j|}{N_f-1}\\
&{}-0.05\|\mathbf{c}_t-\mathbf{c}_0\|_2,
\end{aligned}
\end{equation}
where angular distances are measured in radians. The score encourages angular and temporal separation from the views already chosen while penalizing camera displacement from View~1.
At each step, candidates must satisfy $\|\mathbf{c}_t-\mathbf{c}_0\|_2\leq1.5$ in reconstruction units. If no unselected frame satisfies this constraint, we instead select the remaining frame maximizing $\min_{j\in\mathcal{J}}|t-j|$. The selected frame index is then added to $\mathcal{J}$.

Finally, we manually filter the scene samples, retaining those with recognizable shared content, sufficient viewpoint variation, and adequate image quality.

\subsection{Scene Description Preparation}
\label{app:scene_descriptions}

\begin{figure*}[p]
  \centering
  \includegraphics[width=\textwidth]{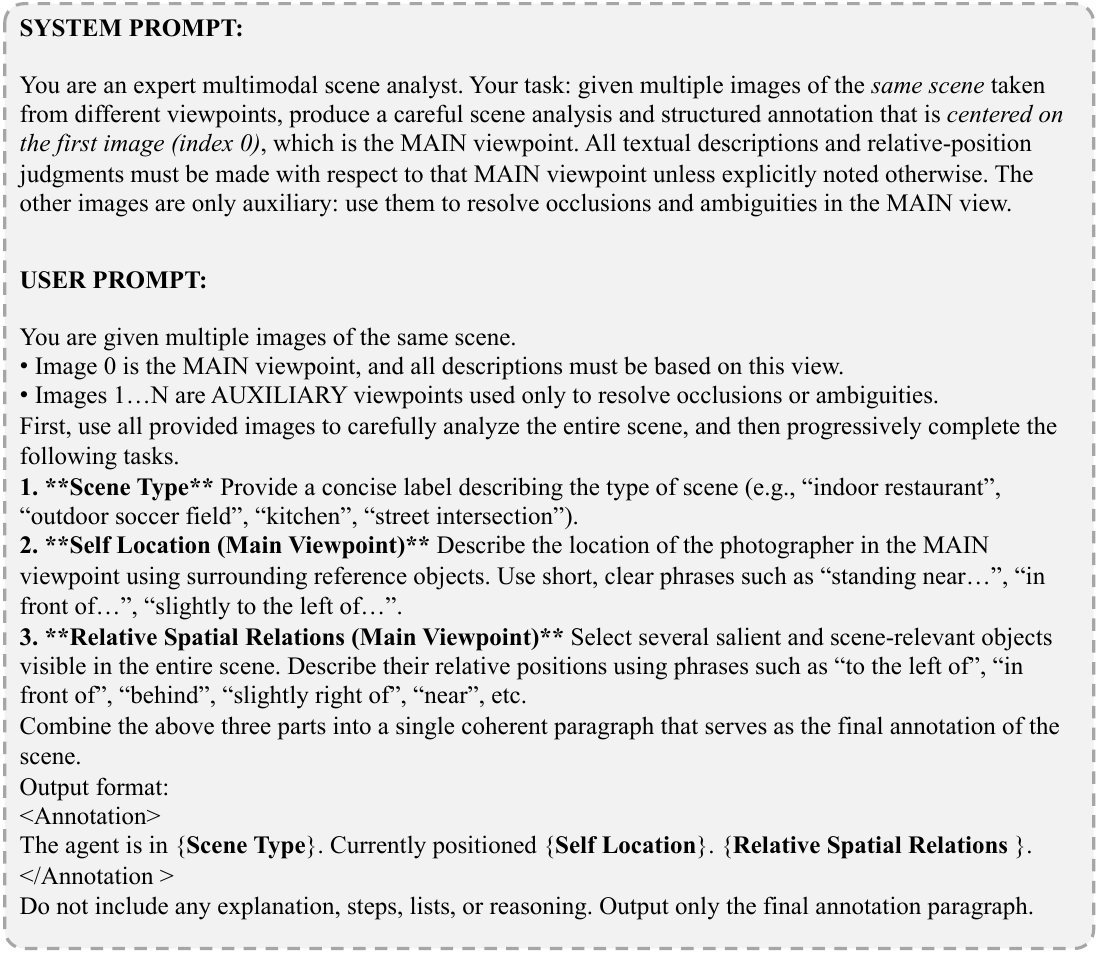}
  \caption{Scene Annotation Prompt.}
  \label{fig:prompt_annotation}
\end{figure*}

\paragraph{Candidate description generation}
We use Gemini~2.5 Pro \cite{comanici2025gemini} to generate candidate descriptions from two or three images of manually selected high-quality scenes, following the prompt in Fig.~\ref{fig:prompt_annotation}. Each description covers the environment, agent location, prominent objects, and their spatial relationships.

\paragraph{Manual verification and refinement}
Following initial inspection and revision, two senior reviewers verify the descriptions against the multi-view images. Unsupported claims are removed, identified object or spatial-relation errors are corrected, and descriptions with unresolved inconsistencies are excluded. As shown in Fig.~\ref{fig:interface}, the review interface presents the images alongside the original and revised descriptions, highlights changes, and allows senior reviewers to accept, reject, or edit revisions.

\subsection{Target Object Selection}
\label{app:query_selection}

\paragraph{Category selection and balancing}
We favor categories with fewer instances within each scene by assigning each category \(l\) a sampling weight of \(1/f_l\), where \(f_l\) is its instance count. This reduces target ambiguity while allowing repeated categories to remain eligible. Each query set includes at most one instance per category, and generic labels are excluded.

\paragraph{Instance filtering and query construction}
Candidates must have valid 3D bounding boxes and be visible in at least one input view according to the projection and occlusion checks described in Appendix~\ref{app:visibility_estimation}. We use category-aware sampling with a fixed random seed to include heading-eligible and multi-view-visible targets where available, then fill the remaining slots using inverse-frequency sampling.

\subsection{Visible-view Annotation}
\label{app:visibility_estimation}

We approximate occlusion using a depth buffer constructed from projected 3D bounding boxes. Each projected box is assigned its object's camera-space center depth.

Within each projected box, pixels are treated as visible if the assigned center depth exceeds the buffer depth by no more than $\max(0.08\,\mathrm{m},0.02d)$ for ScanNet++ or $\max(0.05s,0.02d)$ for Ego4D, where $d$ is the object-center depth and $s$ is the scene's median 3D bounding-box diagonal length. An object is annotated as visible in a view when its visible region covers at least $10\%$ of the projected box area, contains at least $256$ pixels, and spans at least $16$ pixels along at least one image axis.

\begin{figure*}[t]
\centering
\includegraphics[width=\textwidth]{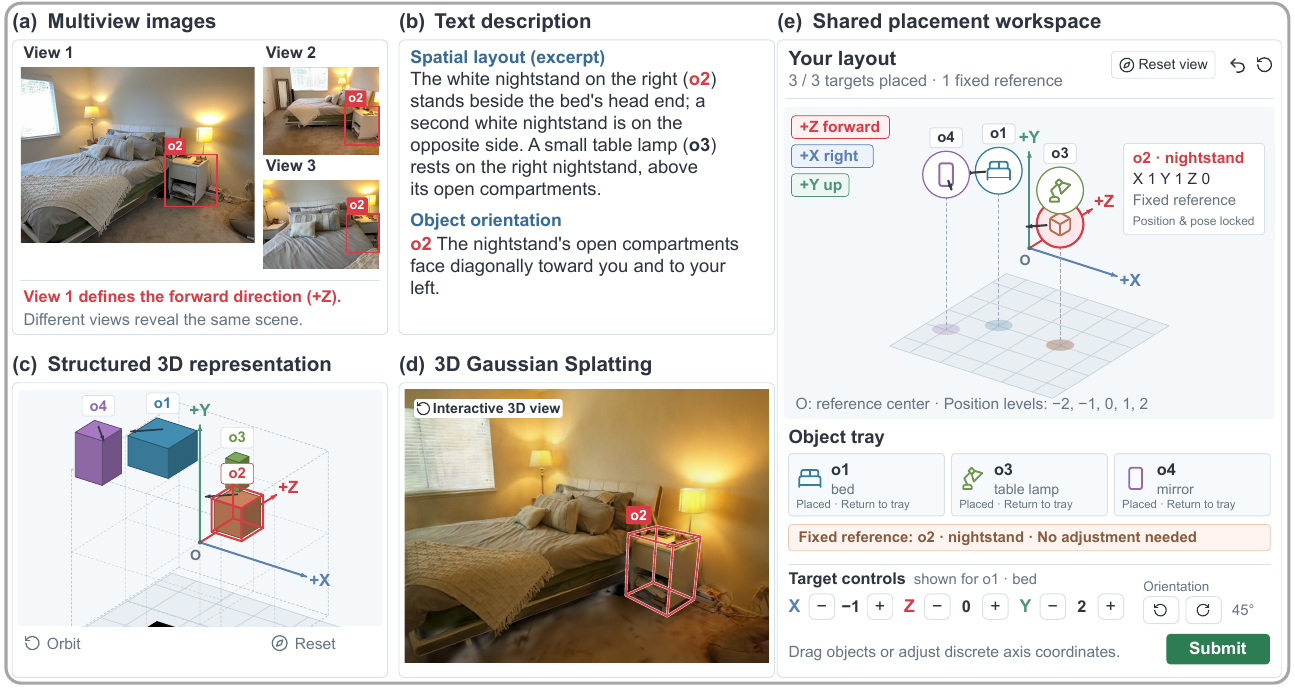}
\caption{Study interface. The reference panels show the four conditions: Images, Text, 3D Layout, and 3D GS. The shared workspace supports target placement and heading adjustment, with the highlighted nightstand (o2) serving as the fixed reference and the remaining objects as placement targets.}
\label{fig:hci-platform}
\end{figure*}

\section{Experiment Details}
\label{app:experiment}

This appendix provides the task prompt, model versions,
and inference settings used in our evaluation.

\subsection{Task Prompt}
\label{app:prompt_task}

\begin{figure*}[p]
  \centering
  \includegraphics[width=\textwidth]{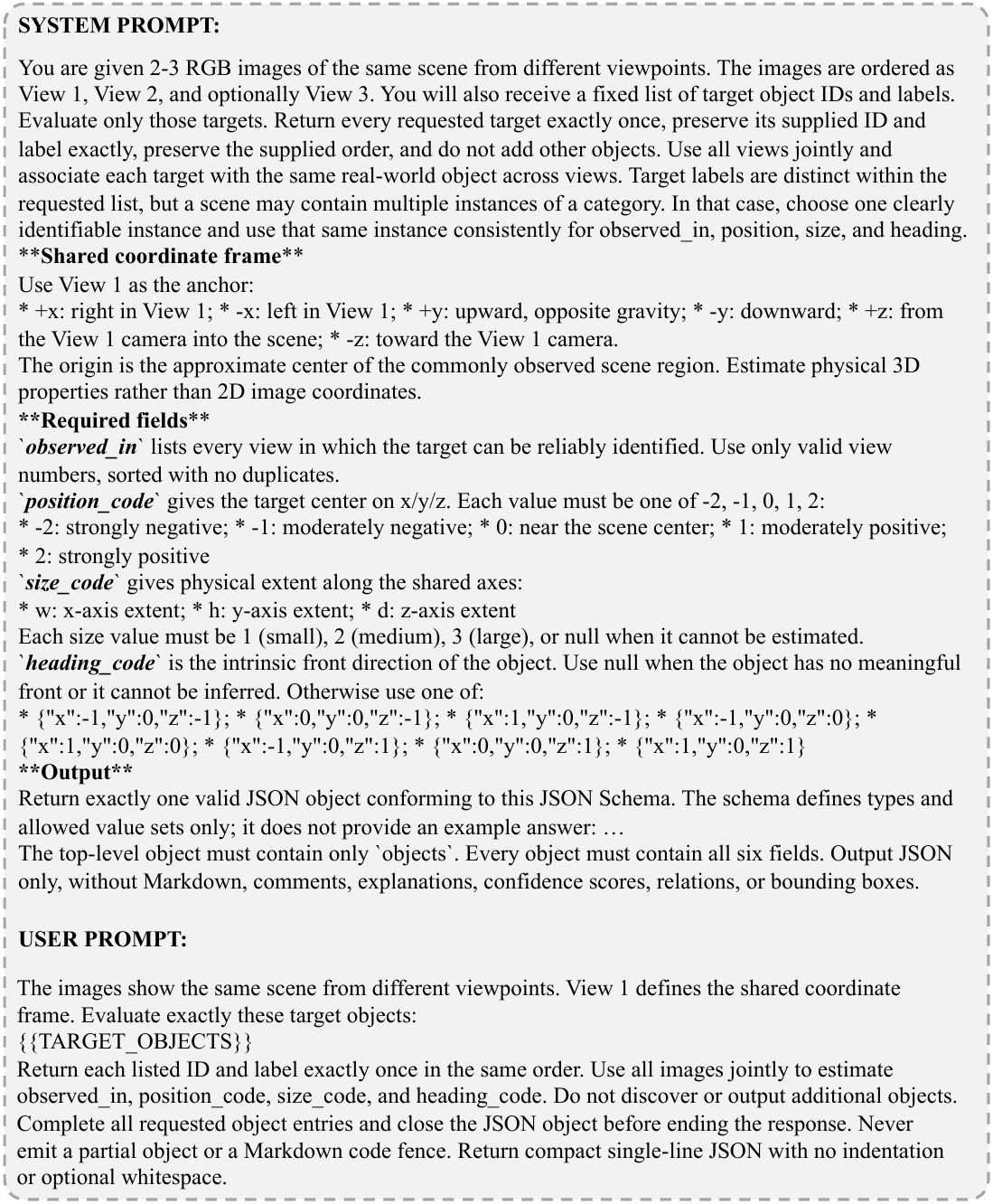}
  \caption{Evaluation prompt for fixed-target multi-view 3D scene representation.}
  \label{fig:prompt_task}
\end{figure*}

Figure~\ref{fig:prompt_task} presents the evaluation prompt,
including the input view ordering, target object specification,
coordinate convention, and required output format.

\subsection{Model Versions and Inference Settings}
\label{app:model_settings}

Table~\ref{tab:model_settings} summarizes the exact model identifiers and inference settings used in our experiments. For Gemma, we use sampling with $\mathrm{top}\mbox{-}k=64$ and $\mathrm{top}\mbox{-}p=0.95$.

\section{Human Interaction Study Details}
\label{app:hci}

\subsection{Allocation Scheme and Study Procedure}
\label{app:allocation_scheme}

Sixteen participants each completed four formal trials under each of the four conditions, yielding 256 trials across 16 scenes. Condition order was counterbalanced using a $4\times4$ balanced Latin square, with four participants assigned to each sequence. The 16 scenes were divided into four fixed sets ($S_1$--$S_4$), each containing four scenes. Within each sequence group, the first participant was assigned sets $S_1$--$S_4$ to conditions A--D, respectively, with this assignment cyclically shifted by one set for each subsequent participant. Each participant followed their assigned condition sequence and completed the corresponding four-scene set in each block without repeating scenes.

Sixteen graduate students participated in the study (aged 23--27 years; mean age: 25 years). All participants were proficient computer users and had no prior experience with similar scene-layout reconstruction tasks. Before formal testing, each participant completed four practice trials, one per condition, using separate scenes to become familiar with the reference representations and placement controls. All participants provided informed consent and received compensation.

During the study, participants used the same editor across all conditions to reconstruct target positions and headings. The user-study interface is shown in Fig.~\ref{fig:hci-platform}.

\subsection{Measures and Aggregation}
\label{app:hci-measures}
Participants are the independent statistical units ($N=16$). For trial-level measures, we first compute scene scores and then average the four scores within each participant and condition. Questionnaires and final preference ranks provide one observation per participant and condition. Table~\ref{tab:hci-complete} in the main text reports means and sample SDs across the 16 participant-level observations. Table~\ref{tab:hci-ordinal} supplements these with medians and quartiles for rating and ranking data.

Relation accuracy evaluates signs of axis-wise differences for annotated relations with unequal ground-truth coordinates; Position accuracy counts exact coordinate-code matches over all required target axes; Position MAE averages absolute coordinate errors over placed targets and axes; Heading angular error is the smallest horizontal angle in $[0^\circ,180^\circ]$ between the reconstructed and reference headings.
Timed duration was capped at 300,s, with the respective loading times excluded. The numbers of timeout trials were 1, 4, 0, and 3 for Images, Text, 3D Layout, and 3D GS, respectively; Adjustments count valid placement, movement, elevation, rotation, and removal events per required target.

\begin{table*}[t]
\centering\footnotesize
\setlength{\tabcolsep}{4pt}
\renewcommand{\arraystretch}{1.13}
\caption{Rating and ranking summaries: median [first quartile, third quartile].}\label{tab:hci-ordinal}
\begin{tabular*}{\textwidth}{@{\extracolsep{\fill}}lrrrr@{}}\toprule
\textbf{Measure} & \textbf{Images} & \textbf{Text} & \textbf{3D Layout} & \textbf{3D GS} \\
\midrule
Mental demand (0--10) & 5.00 [4.75, 6.25] & 8.00 [7.00, 9.00] & 3.00 [2.75, 5.00] & 4.00 [3.00, 5.00] \\
Ease of understanding (1--5) & 3.50 [3.00, 4.00] & 2.00 [1.75, 3.00] & 5.00 [4.00, 5.00] & 4.00 [3.00, 5.00] \\
Temporal demand (0--10) & 3.00 [3.00, 4.25] & 5.50 [4.00, 7.25] & 2.00 [1.00, 4.00] & 3.00 [2.00, 5.00] \\
Self-rated performance (0--10) & 6.00 [6.00, 7.00] & 5.00 [3.00, 5.25] & 8.00 [7.00, 9.00] & 6.50 [5.00, 8.00] \\
Physical demand (0--10) & 5.00 [3.75, 6.00] & 5.00 [5.00, 6.00] & 4.50 [2.75, 6.00] & 5.00 [2.75, 6.00] \\
Final preference rank (1--4) & 3.00 [2.00, 3.00] & 4.00 [4.00, 4.00] & 1.00 [1.00, 2.00] & 2.00 [2.00, 3.00] \\
\bottomrule\end{tabular*}
\end{table*}

\begin{figure}[t]
\centering
\includegraphics[width=\columnwidth]{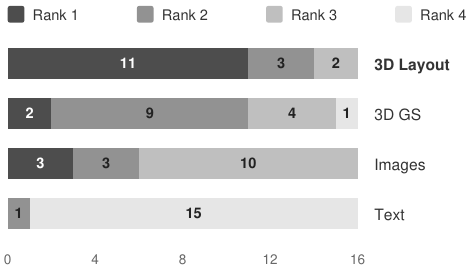}
\caption{Final preference distributions. Rank 1 is most preferred; 3D Layout received 11 first-place and 3 second-place rankings.}
\label{fig:hci-preference}
\end{figure}

\subsection{Statistical Tests and Effect Sizes}
\label{app:statistical_tests}

The omnibus Friedman tests reported are based on 200,000 within-participant permutations of condition labels, using the tie-corrected Friedman statistic $Q$. The corresponding effect size is Kendall's $W=Q/[N(k-1)]$, where $N=16$ and $k=4$. Permutation $p$-values are calculated as $(b+1)/(200000+1)$, where $b$ counts permuted statistics greater than or equal to the observed $Q$. We estimate bootstrap confidence intervals using 50,000 participant-level resamples. For paired comparisons, each resample retains participants' observations under both conditions as a pair, preserving the within-participant structure.

For each pair of conditions, we define participant-level differences as $d_i=x_{i,1}-x_{i,2}$ and perform a two-sided exact paired signed-rank permutation test. After excluding zero differences, we rank their absolute magnitudes, assigning average ranks to ties. Under the null hypothesis of sign symmetry, we enumerate all $2^{n_{\ne0}}$ possible sign configurations, where $n_{\ne0}$ is the number of nonzero paired differences. For each configuration, we calculate the test statistic $T=\min(R_+,R_-)$, where $R_+$ and $R_-$ denote the positive and negative rank sums, respectively. The exact two-sided $p$-value is obtained from the proportion of configurations yielding a statistic no greater than the observed $T$. We quantify the direction and magnitude of paired effects using the matched-pairs rank-biserial correlation, $r_{\mathrm{rb}}=(R_+-R_-)/(R_++R_-)$. Negative values favor the first condition for lower-is-better outcomes, whereas positive values favor it for higher-is-better outcomes.

Table~\ref{tab:hci-pairwise} reports all 72 pairwise comparisons (twelve outcome measures $\times$ six condition pairs). For each comparison, we report the number of nonzero pairs, the test statistic $T$, raw and Holm-adjusted $p$-values ($p_{\mathrm{raw}}$ and $p_{\mathrm H}$), the effect size $r_{\mathrm{rb}}$, and the paired mean difference with its 95\% bootstrap confidence interval. Holm correction is applied jointly across all 72 tests. Bold $p_{\mathrm H}$ values indicate statistically significant differences after correction at $\alpha=0.05$.

\onecolumn
\begingroup
\small
\setlength{\tabcolsep}{3.2pt}
\renewcommand{\arraystretch}{1.08}
\setlength{\LTleft}{0pt}
\setlength{\LTright}{0pt}
\setlength{\LTcapwidth}{\textwidth}
\setlength{\LTpre}{0pt}
\setlength{\LTpost}{0pt}
\begin{longtable}{@{}p{0.12\textwidth}p{0.13\textwidth}>{\raggedleft\arraybackslash}p{0.05\textwidth}>{\raggedleft\arraybackslash}p{0.06\textwidth}>{\raggedleft\arraybackslash}p{0.10\textwidth}>{\raggedleft\arraybackslash}p{0.10\textwidth}>{\raggedleft\arraybackslash}p{0.08\textwidth}>{\raggedleft\arraybackslash}p{\dimexpr0.36\textwidth-14\tabcolsep\relax}@{}}
\caption{Exact paired comparisons for all twelve user-study measures ($N=16$). Bold $p_{\mathrm H}$ values indicate $p_{\mathrm H}<0.05$.}\label{tab:hci-pairwise}\\
\toprule
\textbf{Condition 1} & \textbf{Condition 2} & $n_{\ne0}$ & $T$ & $p_{\mathrm{raw}}$ & $p_{\mathrm H}$ & $r_{\mathrm{rb}}$ & \textbf{Difference [95\% CI]} \\
\midrule
\endfirsthead
\caption[]{Exact paired comparisons (continued).}\\
\toprule
\textbf{First} & \textbf{Second} & $n_{\ne0}$ & $T$ & $p_{\mathrm{raw}}$ & $p_{\mathrm H}$ & $r_{\mathrm{rb}}$ & \textbf{Difference [95\% CI]} \\
\midrule
\endhead
\midrule
\multicolumn{8}{r@{}}{\footnotesize\itshape Continued on the next page.}\\
\endfoot
\bottomrule
\endlastfoot
\rowcolor{gray!12}[0pt][0pt]\multicolumn{8}{@{}l@{}}{\rule{0pt}{2.2ex}\textbf{Relation accuracy (\%)}} \\*
Images & Text & 16 & 19.0 & $0.0092$ & $0.3674$ & $+0.721$ & $+6.442\;[+2.092,\,+10.574]$ \\*
Images & 3D Layout & 16 & 0.0 & $3.05\!\times\!10^{-5}$ & $\boldsymbol{0.0022}$ & $-1.000$ & $-25.243\;[-29.811,\,-20.545]$ \\*
Images & 3D GS & 16 & 57.0 & $0.5966$ & $1.0000$ & $+0.162$ & $+2.045\;[-4.254,\,+8.452]$ \\*
Text & 3D Layout & 16 & 0.0 & $3.05\!\times\!10^{-5}$ & $\boldsymbol{0.0022}$ & $-1.000$ & $-31.685\;[-35.872,\,-27.642]$ \\*
Text & 3D GS & 16 & 45.0 & $0.2522$ & $1.0000$ & $-0.338$ & $-4.397\;[-11.724,\,+3.249]$ \\*
3D Layout & 3D GS & 16 & 0.0 & $3.05\!\times\!10^{-5}$ & $\boldsymbol{0.0022}$ & $+1.000$ & $+27.288\;[+21.258,\,+33.681]$ \\[2pt]
\rowcolor{gray!12}[0pt][0pt]\multicolumn{8}{@{}l@{}}{\rule{0pt}{2.2ex}\textbf{Position accuracy (\%)}} \\*
Images & Text & 15 & 30.5 & $0.0954$ & $1.0000$ & $+0.492$ & $+6.944\;[-0.347,\,+14.062]$ \\*
Images & 3D Layout & 16 & 0.0 & $3.05\!\times\!10^{-5}$ & $\boldsymbol{0.0022}$ & $-1.000$ & $-45.486\;[-53.125,\,-38.368]$ \\*
Images & 3D GS & 16 & 66.5 & $0.9525$ & $1.0000$ & $-0.022$ & $-0.868\;[-10.069,\,+8.160]$ \\*
Text & 3D Layout & 16 & 0.0 & $3.05\!\times\!10^{-5}$ & $\boldsymbol{0.0022}$ & $-1.000$ & $-52.431\;[-58.333,\,-46.007]$ \\*
Text & 3D GS & 13 & 10.0 & $0.0098$ & $0.3713$ & $-0.780$ & $-7.812\;[-12.847,\,-2.951]$ \\*
3D Layout & 3D GS & 16 & 0.0 & $3.05\!\times\!10^{-5}$ & $\boldsymbol{0.0022}$ & $+1.000$ & $+44.618\;[+36.458,\,+52.431]$ \\[2pt]
\rowcolor{gray!12}[0pt][0pt]\multicolumn{8}{@{}l@{}}{\rule{0pt}{2.2ex}\textbf{Position MAE (code levels)}} \\*
Images & Text & 15 & 18.5 & $0.0155$ & $0.5271$ & $-0.692$ & $-0.163\;[-0.271,\,-0.052]$ \\*
Images & 3D Layout & 16 & 0.0 & $3.05\!\times\!10^{-5}$ & $\boldsymbol{0.0022}$ & $+1.000$ & $+0.535\;[+0.438,\,+0.635]$ \\*
Images & 3D GS & 16 & 55.0 & $0.5188$ & $1.0000$ & $-0.191$ & $-0.063\;[-0.192,\,+0.069]$ \\*
Text & 3D Layout & 16 & 0.0 & $3.05\!\times\!10^{-5}$ & $\boldsymbol{0.0022}$ & $+1.000$ & $+0.698\;[+0.609,\,+0.790]$ \\*
Text & 3D GS & 15 & 29.0 & $0.0804$ & $1.0000$ & $+0.517$ & $+0.100\;[+0.003,\,+0.196]$ \\*
3D Layout & 3D GS & 16 & 0.0 & $3.05\!\times\!10^{-5}$ & $\boldsymbol{0.0022}$ & $-1.000$ & $-0.598\;[-0.707,\,-0.481]$ \\[2pt]
\rowcolor{gray!12}[0pt][0pt]\multicolumn{8}{@{}l@{}}{\rule{0pt}{2.2ex}\textbf{Heading error ($^\circ$)}} \\*
Images & Text & 15 & 29.5 & $0.0862$ & $1.0000$ & $-0.508$ & $-11.484\;[-21.328,\,-1.875]$ \\*
Images & 3D Layout & 13 & 1.5 & $7.32\!\times\!10^{-4}$ & $\boldsymbol{0.0381}$ & $+0.967$ & $+11.602\;[+7.031,\,+16.055]$ \\*
Images & 3D GS & 14 & 45.5 & $0.6832$ & $1.0000$ & $-0.133$ & $-2.461\;[-10.081,\,+4.805]$ \\*
Text & 3D Layout & 14 & 4.0 & $7.32\!\times\!10^{-4}$ & $\boldsymbol{0.0381}$ & $+0.924$ & $+23.086\;[+12.070,\,+34.922]$ \\*
Text & 3D GS & 15 & 33.0 & $0.1320$ & $1.0000$ & $+0.450$ & $+9.023\;[-0.234,\,+18.984]$ \\*
3D Layout & 3D GS & 15 & 3.0 & $3.05\!\times\!10^{-4}$ & $\boldsymbol{0.0168}$ & $-0.950$ & $-14.062\;[-20.742,\,-8.086]$ \\[2pt]
\rowcolor{gray!12}[0pt][0pt]\multicolumn{8}{@{}l@{}}{\rule{0pt}{2.2ex}\textbf{Timed duration (s)}} \\*
Images & Text & 16 & 13.0 & $0.0027$ & $0.1208$ & $-0.809$ & $-37.124\;[-49.581,\,-21.354]$ \\*
Images & 3D Layout & 16 & 26.0 & $0.0290$ & $0.7820$ & $+0.618$ & $+21.765\;[+5.800,\,+40.490]$ \\*
Images & 3D GS & 16 & 59.0 & $0.6685$ & $1.0000$ & $-0.132$ & $+0.193\;[-17.376,\,+21.647]$ \\*
Text & 3D Layout & 16 & 1.0 & $6.10\!\times\!10^{-5}$ & $\boldsymbol{0.0038}$ & $+0.985$ & $+58.889\;[+43.089,\,+74.981]$ \\*
Text & 3D GS & 16 & 8.0 & $7.63\!\times\!10^{-4}$ & $\boldsymbol{0.0381}$ & $+0.882$ & $+37.317\;[+20.752,\,+54.406]$ \\*
3D Layout & 3D GS & 16 & 15.0 & $0.0042$ & $0.1840$ & $-0.779$ & $-21.573\;[-35.709,\,-8.967]$ \\[2pt]
\rowcolor{gray!12}[0pt][0pt]\multicolumn{8}{@{}l@{}}{\rule{0pt}{2.2ex}\textbf{Adjustments per target}} \\*
Images & Text & 16 & 64.5 & $0.8681$ & $1.0000$ & $+0.051$ & $+0.193\;[-0.401,\,+0.875]$ \\*
Images & 3D Layout & 15 & 17.5 & $0.0132$ & $0.4636$ & $-0.708$ & $-0.698\;[-1.234,\,-0.214]$ \\*
Images & 3D GS & 16 & 64.5 & $0.8698$ & $1.0000$ & $-0.051$ & $-0.057\;[-0.594,\,+0.490]$ \\*
Text & 3D Layout & 15 & 17.5 & $0.0129$ & $0.4636$ & $-0.708$ & $-0.891\;[-1.505,\,-0.307]$ \\*
Text & 3D GS & 16 & 59.0 & $0.6594$ & $1.0000$ & $-0.132$ & $-0.250\;[-1.010,\,+0.411]$ \\*
3D Layout & 3D GS & 16 & 28.0 & $0.0372$ & $0.9308$ & $+0.588$ & $+0.641\;[-0.068,\,+1.339]$ \\[2pt]

\rowcolor{gray!12}[0pt][0pt]\multicolumn{8}{@{}l@{}}{\rule{0pt}{2.2ex}\textbf{Mental demand (0--10)}} \\*
Images & Text & 14 & 2.5 & $6.10\!\times\!10^{-4}$ & $\boldsymbol{0.0323}$ & $-0.952$ & $-2.188\;[-3.000,\,-1.375]$ \\*
Images & 3D Layout & 13 & 0.0 & $2.44\!\times\!10^{-4}$ & $\boldsymbol{0.0139}$ & $+1.000$ & $+2.250\;[+1.312,\,+3.375]$ \\*
Images & 3D GS & 13 & 13.0 & $0.0232$ & $0.6726$ & $+0.714$ & $+1.125\;[+0.312,\,+1.938]$ \\*
Text & 3D Layout & 14 & 0.0 & $1.22\!\times\!10^{-4}$ & $\boldsymbol{0.0072}$ & $+1.000$ & $+4.438\;[+3.188,\,+5.688]$ \\*
Text & 3D GS & 14 & 2.0 & $4.88\!\times\!10^{-4}$ & $\boldsymbol{0.0264}$ & $+0.962$ & $+3.312\;[+2.188,\,+4.375]$ \\*
3D Layout & 3D GS & 11 & 3.5 & $0.0068$ & $0.2871$ & $-0.894$ & $-1.125\;[-1.875,\,-0.500]$ \\[2pt]
\rowcolor{gray!12}[0pt][0pt]\multicolumn{8}{@{}l@{}}{\rule{0pt}{2.2ex}\textbf{Ease of understanding (1--5)}} \\*
Images & Text & 13 & 4.0 & $0.0020$ & $0.0918$ & $+0.912$ & $+1.188\;[+0.688,\,+1.688]$ \\*
Images & 3D Layout & 14 & 0.0 & $1.22\!\times\!10^{-4}$ & $\boldsymbol{0.0072}$ & $-1.000$ & $-1.250\;[-1.625,\,-0.875]$ \\*
Images & 3D GS & 11 & 12.0 & $0.0654$ & $1.0000$ & $-0.636$ & $-0.438\;[-0.750,\,-0.062]$ \\*
Text & 3D Layout & 15 & 0.0 & $6.10\!\times\!10^{-5}$ & $\boldsymbol{0.0038}$ & $-1.000$ & $-2.438\;[-3.000,\,-1.812]$ \\*
Text & 3D GS & 14 & 7.5 & $0.0024$ & $0.1123$ & $-0.857$ & $-1.625\;[-2.375,\,-0.875]$ \\*
3D Layout & 3D GS & 11 & 4.5 & $0.0088$ & $0.3604$ & $+0.864$ & $+0.812\;[+0.375,\,+1.312]$ \\[2pt]
\pagebreak
\rowcolor{gray!12}[0pt][0pt]\multicolumn{8}{@{}l@{}}{\rule{0pt}{2.2ex}\textbf{Temporal demand (0--10)}} \\*
Images & Text & 14 & 5.0 & $0.0013$ & $0.0645$ & $-0.905$ & $-2.062\;[-3.000,\,-1.125]$ \\*
Images & 3D Layout & 14 & 15.0 & $0.0160$ & $0.5277$ & $+0.714$ & $+1.250\;[+0.375,\,+2.250]$ \\*
Images & 3D GS & 10 & 22.5 & $0.6562$ & $1.0000$ & $+0.182$ & $+0.000\;[-0.875,\,+0.688]$ \\*
Text & 3D Layout & 13 & 0.0 & $2.44\!\times\!10^{-4}$ & $\boldsymbol{0.0139}$ & $+1.000$ & $+3.312\;[+2.062,\,+4.688]$ \\*
Text & 3D GS & 13 & 13.0 & $0.0183$ & $0.5601$ & $+0.714$ & $+2.062\;[+0.688,\,+3.250]$ \\*
3D Layout & 3D GS & 13 & 14.5 & $0.0239$ & $0.6726$ & $-0.681$ & $-1.250\;[-2.312,\,-0.250]$ \\[2pt]
\rowcolor{gray!12}[0pt][0pt]\multicolumn{8}{@{}l@{}}{\rule{0pt}{2.2ex}\textbf{Self-rated performance (0--10)}} \\*
Images & Text & 12 & 5.5 & $0.0063$ & $0.2729$ & $+0.859$ & $+1.688\;[+0.750,\,+2.625]$ \\*
Images & 3D Layout & 14 & 14.0 & $0.0095$ & $0.3713$ & $-0.733$ & $-1.188\;[-2.125,\,+0.125]$ \\*
Images & 3D GS & 12 & 27.0 & $0.3872$ & $1.0000$ & $-0.308$ & $-0.375\;[-1.062,\,+0.312]$ \\*
Text & 3D Layout & 13 & 13.0 & $0.0181$ & $0.5601$ & $-0.714$ & $-2.875\;[-4.500,\,-0.875]$ \\*
Text & 3D GS & 12 & 9.5 & $0.0166$ & $0.5312$ & $-0.756$ & $-2.062\;[-3.375,\,-0.688]$ \\*
3D Layout & 3D GS & 12 & 15.0 & $0.0586$ & $1.0000$ & $+0.615$ & $+0.812\;[-0.188,\,+1.688]$ \\[2pt]
\rowcolor{gray!12}[0pt][0pt]\multicolumn{8}{@{}l@{}}{\rule{0pt}{2.2ex}\textbf{Physical demand (0--10)}} \\*
Images & Text & 10 & 15.5 & $0.2246$ & $1.0000$ & $-0.436$ & $-0.438\;[-1.250,\,+0.438]$ \\*
Images & 3D Layout & 9 & 10.0 & $0.1758$ & $1.0000$ & $+0.556$ & $+0.750\;[-0.062,\,+1.812]$ \\*
Images & 3D GS & 12 & 32.5 & $0.6592$ & $1.0000$ & $+0.167$ & $+0.188\;[-0.562,\,+0.938]$ \\*
Text & 3D Layout & 11 & 11.5 & $0.0635$ & $1.0000$ & $+0.652$ & $+1.188\;[+0.188,\,+2.500]$ \\*
Text & 3D GS & 9 & 11.0 & $0.2109$ & $1.0000$ & $+0.511$ & $+0.625\;[-0.438,\,+1.562]$ \\*
3D Layout & 3D GS & 12 & 25.0 & $0.3052$ & $1.0000$ & $-0.359$ & $-0.562\;[-1.438,\,+0.250]$ \\[2pt]
\rowcolor{gray!12}[0pt][0pt]\multicolumn{8}{@{}l@{}}{\rule{0pt}{2.2ex}\textbf{Final preference rank (1--4)}} \\*
Images & Text & 16 & 0.0 & $3.05\!\times\!10^{-5}$ & $\boldsymbol{0.0022}$ & $-1.000$ & $-1.438\;[-1.812,\,-1.125]$ \\*
Images & 3D Layout & 16 & 26.5 & $0.0290$ & $0.7820$ & $+0.610$ & $+1.000\;[+0.312,\,+1.625]$ \\*
Images & 3D GS & 16 & 56.0 & $0.5713$ & $1.0000$ & $+0.176$ & $+0.188\;[-0.500,\,+0.875]$ \\*
Text & 3D Layout & 16 & 1.5 & $9.16\!\times\!10^{-5}$ & $\boldsymbol{0.0055}$ & $+0.978$ & $+2.438\;[+1.875,\,+2.875]$ \\*
Text & 3D GS & 16 & 9.5 & $7.63\!\times\!10^{-4}$ & $\boldsymbol{0.0381}$ & $+0.860$ & $+1.625\;[+1.000,\,+2.125]$ \\*
3D Layout & 3D GS & 16 & 21.0 & $0.0116$ & $0.4302$ & $-0.691$ & $-0.812\;[-1.250,\,-0.312]$ \\[2pt]
\end{longtable}
\endgroup
\twocolumn

\end{document}